\documentclass[10pt,twocolumn,letterpaper]{article}

\PassOptionsToPackage{table,svgnames}{xcolor}
\usepackage{cvpr}

\usepackage{amsmath,amsfonts,bm}

\def\eqref#1{equation~\ref{#1}}

\def\1{\bm{1}}

\DeclareMathAlphabet{\mathsfit}{\encodingdefault}{\sfdefault}{m}{sl}
\SetMathAlphabet{\mathsfit}{bold}{\encodingdefault}{\sfdefault}{bx}{n}

\usepackage{algpseudocode}
\usepackage[ruled,vlined,linesnumbered]{algorithm2e}
\usepackage{marvosym}
\usepackage{stackengine}
\usepackage{multirow}
\usepackage{makecell}
\usepackage{siunitx}
\usepackage{colortbl}
\usepackage{pifont}
\usepackage[T1]{fontenc}
\usepackage{nicefrac}
\usepackage{microtype}
\usepackage{titletoc}
\usepackage{placeins}

\definecolor{mylightblue}{RGB}{85,137,201}
\definecolor{algblue}{RGB}{35,86,160}

\DontPrintSemicolon
\newcommand{\algstage}[1]{%
    \tcp{\textcolor{black}{\textbf{#1}}}%
}

\definecolor{cvprblue}{rgb}{0.21,0.49,0.74}
\usepackage[pagebackref,breaklinks,colorlinks,allcolors=cvprblue]{hyperref}

\def\confName{CVPR}
\def\confYear{2027}

\title{InteractVLA: Self-Improving Autonomous Driving through Imagined Interaction}
\author{%
  Pin Tang$^{1}$ \quad Guoqing Wang$^{1}$ \quad Xiangxuan Ren$^{1}$ \quad Haoyu Zhao$^{2}$ \\
  Guodongfang Zhao$^{3}$ \quad Liping Hou$^{3}$ \quad Chao Ma$^{1}$\thanks{Corresponding author.} \\
  $^{1}$\,MoE Key Lab of Artificial Intelligence, AI Institute, Shanghai Jiao Tong University \\
  $^{2}$\,National University of Singapore \qquad $^{3}$\,Huawei Noah's Ark Lab \\
  {\ttfamily\small \{pin.tang, guoqing.wang, bunny\_renxiangxuan, chaoma\}@sjtu.edu.cn} \\
  {\ttfamily\small zhaohaoyu@nus.edu.sg} \qquad {\ttfamily\small \{zhaoguodongfang, houliping1\}@huawei.com} \\
  {\small Project page: \texttt{https://interactvla.github.io/}}%
}

\begin{document}
\raggedbottom
\maketitle

\begingroup
\flushbottom
\setlength{\textfloatsep}{9pt plus 2pt minus 2pt}
\setlength{\dbltextfloatsep}{9pt plus 2pt minus 2pt}
\setlength{\floatsep}{7pt plus 2pt minus 1pt}
\setlength{\dblfloatsep}{7pt plus 2pt minus 1pt}
\captionsetup[figure]{skip=4pt}
\begin{abstract}
Vision-Language-Action (VLA) models have shown strong potential for autonomous driving, yet their learning remains largely confined to fixed offline demonstrations. Such offline training provides little supervision from the states and consequences induced by the policy’s own decisions, limiting continual self-improvement.
We present \textbf{InteractVLA}, a framework for self-improving autonomous driving through \emph{imagined interaction}. Rather than using predicted futures only for reasoning or action evaluation, InteractVLA converts action-conditioned future transitions into multi-step policy-induced experience for policy optimization.
To enable efficient imagined interaction, we introduce an \emph{Asymmetric Action-Transition Dual Transformer} that jointly performs action generation and transition modeling within a single forward pass, while compact \emph{transition tokens} capture action-induced changes without reconstructing complete future observations. We further propose \emph{interaction-aware feedback} to maintain reliable supervision as imagined states deviate from logged traffic, together with an interaction-specific \emph{return-to-go} objective for temporal credit assignment under GRPO.
On NAVSIM v1, NAVHARD, and Bench2Drive, InteractVLA achieves 93.2 PDMS, 41.2 EPDMS, and a Driving Score of 91.13, respectively. Under 5-second continued planning on NAVSIM, it achieves 88.3 PDMS, outperforming DynVLA by 8.4 points. These results demonstrate the effectiveness of learning from imagined interactions for self-improving autonomous driving.

\end{abstract}

\section{Introduction}
\label{sec:introduction}

\begin{figure*}[t]
    \centering
    \includegraphics[width=\textwidth]{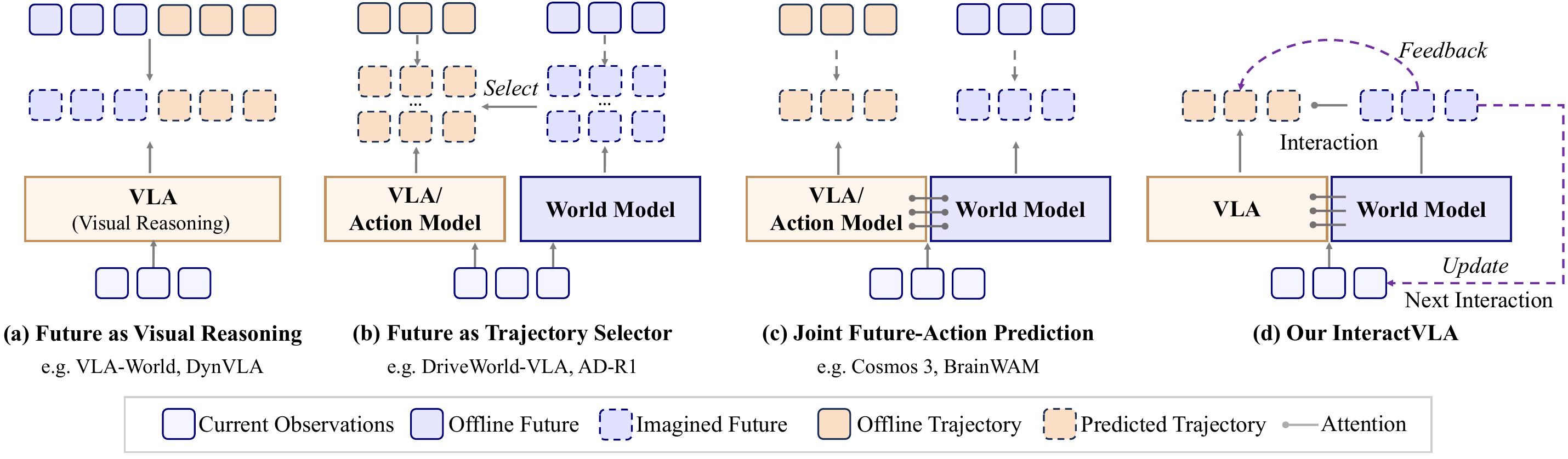}
    \caption{
    \textbf{From decision-centric world modeling to imagined interaction.}
    Existing approaches primarily use imagined futures within the current planning step, including
    (a) visual reasoning,
    (b) candidate trajectory selection, and
    (c) joint modeling of future scenes and driving actions.
    (d) \textbf{InteractVLA} instead learns through imagined interactions for self-improvement.
    }
    \label{fig:intro}
    \vspace{-2mm}
\end{figure*}
Existing Vision-Language-Action (VLA) models~\citep{wang2025omnidrive,zhou2026autovla,zhou2026spanvla} for autonomous driving are primarily trained on fixed offline demonstrations. Although such data provides strong supervision for imitation learning, the training experience does not change with the policy itself: as the policy evolves, it receives little new supervision from the states and outcomes induced by its own decisions. A self-improving driving policy should instead learn from such policy-induced experience. By interacting with the environment, the policy can explore alternative actions, observe their consequences, and use the resulting feedback to improve subsequent behavior~\citep{kaelbling1996reinforcement,ross2011reduction}. In practice, however, collecting this experience in physical traffic is difficult to scale, since repeated exploration is costly and imperfect actions may introduce safety risks. 
This raises a fundamental question: \emph{how can driving models acquire sufficient interaction experience for self-improvement without extensive real-world trial and error?}

World models offer a promising route toward self-improvement by predicting plausible future states.
\textcolor{black}{However, many approaches are
\emph{decision-centric}: imagined futures are used to improve the current decision rather than
to create new interaction experience for updating the policy.}
In Fig.~\ref{fig:intro}(a), future predictions serve as auxiliary visual reasoning for the current
observation~\citep{vlaworld,dynvla}.
In Fig.~\ref{fig:intro}(b), they evaluate or select among candidate trajectories generated from the
same observed state~\citep{driveworldvla,adr1}.
More recent methods jointly model future scenes and driving actions
(Fig.~\ref{fig:intro}(c))~\citep{drivevlaw0,cosmos3,zhan2026brainwam},
but the predicted future primarily remains part of the current prediction process.
Across these formulations, the imagined state is not explicitly turned into the next
policy-induced training state, evaluated for feedback, and used to update the policy.
\textcolor{black}{These examples do not explicitly close the full learning loop between \emph{action, consequence, feedback, and policy update}.}

Closing this loop appears straightforward: one could recursively feed the predicted future state
back to the VLA, turning the joint action-future prediction in Fig.~\ref{fig:intro}(c) into the
multi-step interaction illustrated in Fig.~\ref{fig:intro}(d).
At each step, the VLA predicts an action, the world model predicts its consequence, and the resulting
state becomes the input to the next planning step.
Such rollouts expose the policy to states induced by its own decisions and therefore provide
new experience for self-improvement.
Making this idea practical, however, is non-trivial.
First, repeatedly alternating between action generation and future prediction makes multi-step
interaction computationally expensive.
Second, as imagined states progressively depart from logged traffic, conventional replay-based
evaluation~\citep{adr1,dynvla} becomes increasingly unreliable.
Third, optimizing individual interaction steps independently ignores how early decisions affect later
states and downstream planning outcomes.
Thus, the challenge is not merely to predict plausible futures, but to transform policy-induced futures
into \emph{efficient, reliable, and temporally coherent learning experience}.

To this end, we introduce \textbf{InteractVLA}, a framework for self-improving autonomous driving through \emph{imagined interaction}.
Unlike the decision-centric formulations in Fig.~\ref{fig:intro}(a-c), InteractVLA explicitly closes
the interaction-learning loop in Fig.~\ref{fig:intro}(d):
the VLA produces an action, the world model predicts the corresponding state transition, and the
predicted state is fed back to the policy to continue interaction.
The resulting multi-step trajectory is then evaluated to obtain feedback, which is propagated across
interaction steps and used to update the VLA.
The updated policy can subsequently generate new interactions, allowing its own decisions and
consequences to continually expand the experience used for optimization.

\begin{figure*}[t]
    \centering
    \includegraphics[width=\linewidth]{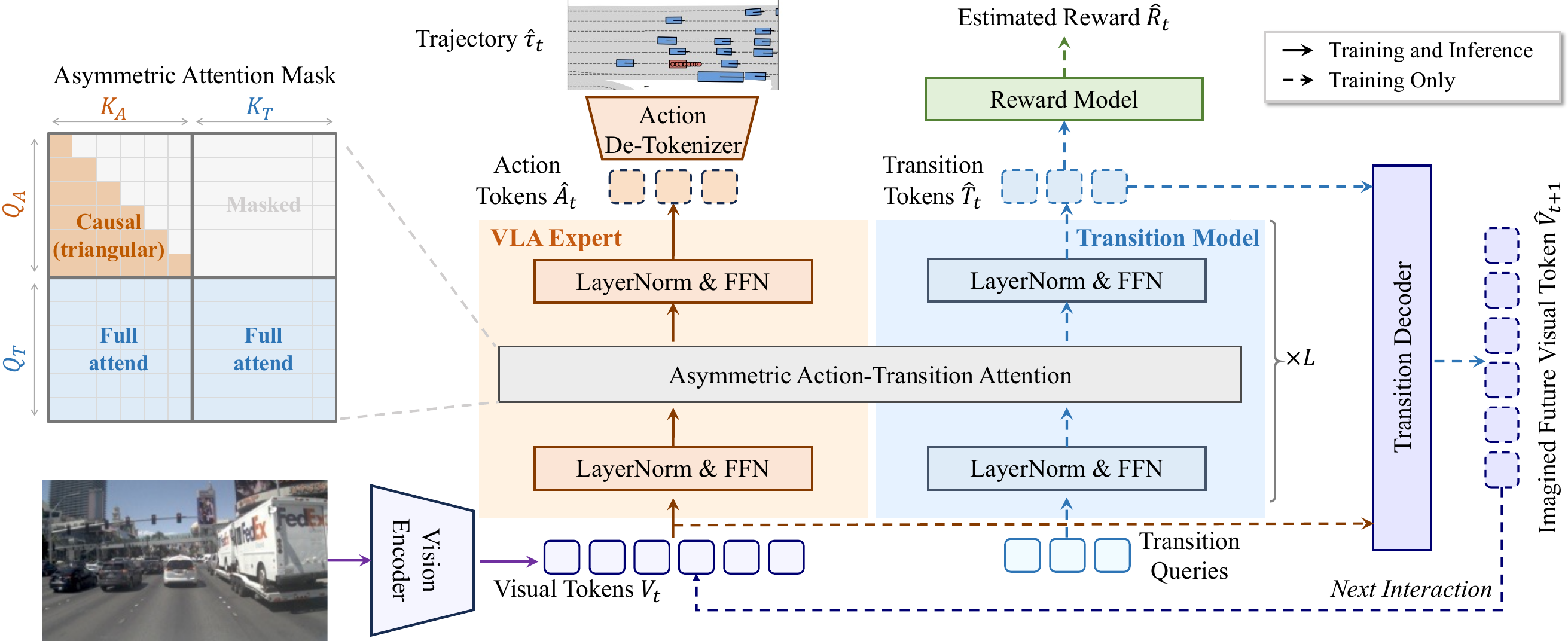}
    \caption{
        \textbf{Asymmetric Action-Transition Dual Transformer.}
        The VLA predicts action tokens, which are decoded into a continuous
        driving trajectory.
        Transition queries attend to action representations and predict
        transition tokens describing the corresponding scene changes.
        A transition decoder maps these tokens to future visual tokens, while
        the Reward Model provides trajectory feedback during training.
        Dashed components are removed at inference.
    }
    \label{fig:framework}
    \vspace{12pt}
\end{figure*}

To make this process efficient, we introduce an \emph{Asymmetric Action-Transition Dual Transformer} with a VLA and a World Model pathway, which performs action generation and action-conditioned future prediction within a single forward pass.
Instead of reconstructing complete future observations, the world-modeling pathway represents action-induced changes between consecutive observations using compact \emph{transition tokens}, substantially reducing the cost of imagined rollouts. 
The world-modeling pathway is used only during training to generate imagined interactions and is removed at inference.
To maintain reliable learning signals as imagined states depart from logged traffic, we propose \emph{interaction-aware feedback} that adaptively combines replay-based evaluation with learned estimates according to visual correspondence.
Third, we introduce an interaction-specific \emph{return-to-go} to propagate feedback across interaction steps and incorporate it into Group-Relative Policy Optimization (GRPO)~\citep{grpo} for self-improvement from multi-step imagined experience.

We evaluate InteractVLA on NAVSIM~\citep{navsim} and Bench2Drive~\citep{jia2024bench2drive}, together with continuation settings that assess planning over successive interaction steps. InteractVLA achieves {93.2 PDMS} under the standard 4-second NAVSIM setting and a Driving Score of {91.13} on Bench2Drive. Under 5-second continuation on NAVSIM, it further achieves {88.3 PDMS}, outperforming the previous state-of-the-art DynVLA by {10.5\%} relatively. These results demonstrate strong standard planning performance while validating the effectiveness of imagined interaction for continued planning under policy-induced states.
Our contributions are summarized as follows:
\begin{itemize}

\item We formulate \emph{imagined interaction} as a learning paradigm for self-improving autonomous driving, where a VLA generates experience from its own decisions through action-conditioned world-model rollouts and learns from the resulting consequences.

\item We propose \textbf{InteractVLA}, which enables efficient and reliable imagined interaction through an \emph{Asymmetric Action-Transition Dual Transformer}, \emph{interaction-aware feedback}, and interaction-specific \emph{return-to-go} optimization.

\item Extensive experiments demonstrate strong conventional closed-loop planning performance and substantial gains across successive imagined interaction steps, validating the effectiveness of the proposed learning paradigm.

\end{itemize}

\section{Related Work}
\label{sec:related_work}


\noindent\textbf{VLA for Autonomous Driving.}
Vision-language models have recently been extended from driving scene understanding to trajectory planning, leveraging large-scale multimodal knowledge for complex driving decisions~\citep{emma}.
DriveVLM~\citep{drivevlm} and OmniDrive~\citep{wang2025omnidrive} integrate visual reasoning with planning, while OpenDriveVLA~\citep{opendrivevla} further unifies multimodal perception and action generation within VLA architectures.
Recent studies increasingly introduce reinforcement learning to strengthen planning and reasoning:
AutoVLA~\citep{zhou2026autovla} applies GRPO-based reinforcement fine-tuning, Drive-R1~\citep{li2026driver1} aligns reasoning with trajectory planning through task-specific rewards, and \textcolor{black}{CLEAR~\citep{shi2026clear} explores closed-loop reinforcement learning in driving simulators}.
They primarily optimize policies from offline supervision or predefined rewards.
Instead, InteractVLA constructs the learning environment itself through world modeling, enabling the policy to learn from imagined interaction.

\noindent\textbf{World Models in Autonomous Driving.}
World models have been increasingly explored for predictive modeling in autonomous driving.
Early works focus on controllable future generation in image, occupancy, or latent spaces~\citep{hu2023gaia,wang2024drivedreamer,wang2024drivewm,gao2024vista,zheng2024occworld,li2025law}.
More recent studies incorporate future prediction into decision-making, including trajectory evaluation and selection~\citep{li2025wote,zheng2025world4drive}, joint future-action modeling~\citep{chen2025drivinggpt,zhou2026drivedreamerpolicy}, and VLA training or reasoning~\citep{drivevlaw0,dynvla,driveworldvla,liu2026uniworldvla,vlaworld}.
Despite increasingly tight coupling with planning, predicted futures are primarily used as supervision, reasoning context, or decision-time evaluation.
In contrast, \textbf{InteractVLA} treats the world model as an \emph{interaction engine} for policy learning, enabling imagined interaction and optimization from feedback across successive decisions.

\noindent\textbf{Policy Learning through Interaction and Imagination.}
Learning policies from imagined experience has been extensively studied in model-based reinforcement learning.
PlaNet~\citep{hafner2019learning} performs planning with learned latent dynamics, while the Dreamer family~\citep{hafner2019dream,hafner2023mastering} further optimizes policies from imagined rollouts generated by a learned world model.
In autonomous driving, recent VLA approaches explore reinforcement learning through trajectory-level rewards or closed-loop interaction~\citep{zhou2026autovla,li2026driver1,shi2026clear}, while IRL-VLA~\citep{jiang2025irl} introduces a reward world model for efficient policy optimization.
\textcolor{black}{GeRo~\citep{b2d_yasarla2026gero} combines autoregressive latent scenario rollouts with reinforcement learning from safety and semantic feedback. InteractVLA instead focuses on action-conditioned imagined observations, interaction-aware feedback, and step-specific returns for policy optimization across successive decisions.}

\section{Methodology}
\label{sec:method}

\begin{figure*}[t]
    \centering
    \includegraphics[width=\linewidth]{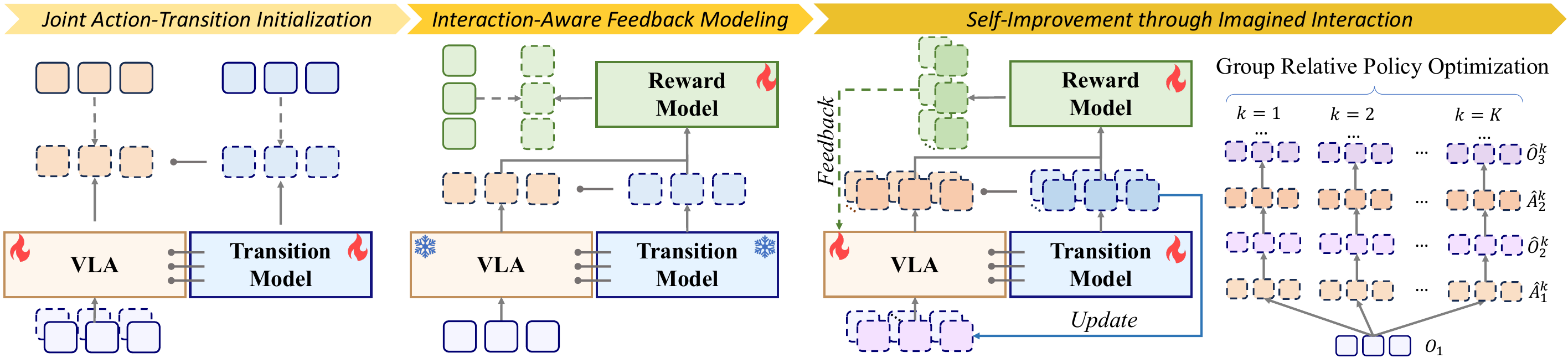}
    \caption{
        \textbf{Three-stage training pipeline of InteractVLA.}
        Stage I jointly initializes action and transition prediction.
        Stage II learns interaction-aware trajectory feedback.
        Stage III performs policy optimization from multi-step imagined
        interactions.
    }
    \label{fig:training}
\end{figure*}

\subsection{Overview}
\label{sec:method_overview}

We present \textbf{InteractVLA}, a framework for self-improving autonomous
driving.
InteractVLA augments a driving VLA with a lightweight transition pathway that
models action-conditioned scene evolution during training.
An \emph{Asymmetric Action-Transition Dual Transformer} couples action
generation and transition modeling within a shared forward pass while
preserving an independent VLA pathway.
Training proceeds in three stages.
We first initialize action and transition prediction on logged driving data,
then learn trajectory feedback beyond the logged context, and finally optimize
the VLA using model-generated experience.

\subsection{Asymmetric Action-Transition Dual Transformer}
\label{sec:dual_transformer}

Modeling the consequence of a driving action typically requires a VLA for
action prediction followed by a separate world model for future prediction.
Such sequential execution introduces substantial overhead during training.
We instead integrate the two processes into an
\emph{Asymmetric Action-Transition Dual Transformer}, as illustrated in
Fig.~\ref{fig:framework}.
It consists of an \emph{action pathway}, instantiated by the driving VLA, and
a lightweight \emph{transition pathway} that models the self-induced scene changes.

\noindent\textbf{Action and Transition Representations.}
Given a driving observation $O_t$, the vision encoder extracts visual tokens
$\mathbf{V}_t$.
The VLA autoregressively predicts action tokens
\begin{equation}
    \hat{A}_t
    \sim
    \pi_{\theta}(\cdot\mid\mathbf{V}_t),
\end{equation}
which are converted by an action de-tokenizer $\mathcal{D}_A$ into a continuous
driving trajectory,
\begin{equation}
    \hat{\tau}_t
    =
    \mathcal{D}_A(\hat{A}_t).
    \label{eq:action_decode}
\end{equation}
Throughout the paper, $A_t$ denotes the discrete policy output and $\tau_t$
its decoded trajectory.

Instead of predicting complete future observations, we represent scene changes
using compact discrete \emph{transition tokens} following~\cite{dynvla} (see Supp.~\ref{sec:supp_transition_token} for more details).
A transition tokenizer is pretrained on consecutive driving observations and
kept fixed thereafter.
Conditioned on the representations produced during action generation, the
transition pathway predicts transition tokens $\hat{T}_t$ describing the
corresponding change of the visual scene.

\noindent\textbf{Asymmetric Action-Transition Attention.}
Action and transition prediction have a directional dependency:
transition prediction should condition on the generated action, whereas action
generation should remain independent of transition representations.
We enforce this dependency using
\begin{equation}
    \mathbf{M}
    =
    \begin{bmatrix}
        \mathbf{M}_{\mathrm{causal}} & -\infty \\
        \mathbf{0} & \mathbf{0}
    \end{bmatrix},
    \label{eq:asymmetric_attention}
\end{equation}
where rows and columns correspond to the action and transition streams.
The action stream follows standard causal attention and cannot attend to the
transition stream, while transition queries fully attend to the action
representations.
The two pathways share attention computation but retain independent
normalization and feed-forward layers.
This design allows transition prediction to reuse VLA representations without
introducing additional dependencies into action generation.

\noindent\textbf{Transition Decoding.}
The transition pathway predicts compact scene changes rather than explicit
future observations.
A fixed transition decoder $\mathcal{D}_T$ maps the predicted transition tokens
to the corresponding future visual representation,
\begin{equation}
    \tilde{\mathbf{V}}_{t+1}
    =
    \mathcal{D}_T
    \left(
        \mathbf{V}_t,
        \hat{T}_t
    \right).
    \label{eq:transition_decode}
\end{equation}
The decoder directly produces visual tokens instead of reconstructing
pixel-space images, avoiding an additional image-generation and
vision-encoding process.
Since action generation does not depend on the transition pathway, all
transition-related components can be removed at inference.


\subsection{Three-Stage Training}
\label{sec:training}

\subsubsection{Stage I: Joint Action-Transition Initialization}
\label{sec:supervised_initialization}

As shown in Fig.~\ref{fig:training}, we first initialize the action and transition pathways on logged driving data.
Given logged visual tokens $\mathbf{V}_t^{\mathrm{log}}$, the action pathway is
supervised with expert action tokens $A_t^{*}$, while the transition pathway
predicts the corresponding transition-token target $T_t^{*}$.

The VLA is later exposed to visual representations produced by the transition
decoder, whose distribution differs from that of visual tokens extracted from
real observations.
We therefore additionally include reconstructed contexts during
initialization.
Given the transition target between two logged observations, we reconstruct
\begin{equation}
    \tilde{\mathbf{V}}_{t+1}
    =
    \mathcal{D}_T
    \left(
        \mathbf{V}_t^{\mathrm{log}},
        T_t^{*}
    \right),
    \label{eq:expert_reconstruction}
\end{equation}
and supervise the VLA to predict the corresponding expert action from
$\tilde{\mathbf{V}}_{t+1}$.
We refer to this reconstructed-context supervision as observation adaptation.
These samples improve robustness to transition-decoder artifacts while
preserving supervision on the logged distribution.

The Stage-I objective is
\begin{equation}
    \mathcal{L}_{\mathrm{SFT}}
    =
    \mathcal{L}_{A}^{\mathrm{real}}
    +
    \lambda_T \mathcal{L}_{T}^{\mathrm{real}}
    +
    \lambda_R \mathcal{L}_{A}^{\mathrm{rec}},
    \label{eq:pipeline_sft}
\end{equation}
where $\mathcal{L}_{A}$ and $\mathcal{L}_{T}$ denote token-level action and
transition prediction losses.
We initialize $\lambda_R=0$ and gradually increase it during training.
Reconstructed contexts are generated without gradient propagation, and
transition supervision is applied only to logged observation pairs.

\subsubsection{Stage II: Interaction-Aware Feedback Modeling}
\label{sec:interaction_feedback}

Replay-based trajectory evaluation relies on logged future traffic and is most
reliable when the evaluated context remains close to the recorded one.
Once the visual context deviates from logged traffic, the recorded future may
no longer provide an accurate reference for evaluation.
We therefore introduce a \emph{Reward Model} to estimate traffic-dependent
trajectory quality from the generated context.

Following prior work~\citep{dynvla,zhou2026autovla,driveworldvla,navsim}, we use PDMS as
the feedback signal.
We retain the replay-based estimates of drivable-area compliance,
ego progress, and comfort, and adapt the NC and TTC components
using transition-based predictions.

Rather than replacing replay evaluation entirely, we combine the two estimates
according to their visual correspondence.
Let $s_t\in[0,1]$ denote the similarity between an imagined visual context
$\tilde{\mathbf{V}}_t$ and its logged counterpart
$\mathbf{V}_t^{\mathrm{log}}$.
For each traffic-dependent component
$m\in\{\mathrm{NC},\mathrm{TTC}\}$, we compute
\begin{equation}
    \tilde{q}_t^{m}
    =
    s_t q_{t,\mathrm{rep}}^{m}
    +
    (1-s_t)q_{t,\mathrm{rm}}^{m},
    \label{eq:interaction_feedback}
\end{equation}
where $q_{t,\mathrm{rep}}^{m}$ and $q_{t,\mathrm{rm}}^{m}$ denote the replay-
and Reward-Model estimates (Fig.~\ref{fig:training}), respectively.
Higher correspondence therefore assigns greater weight to replay evaluation,
while the Reward Model becomes increasingly important as the generated context
departs from logged traffic.

{\color{black}
The fused NC and TTC estimates are combined with the directly evaluated PDMS
components to produce the trajectory reward. To improve reward estimation beyond
expert demonstrations, we incorporate perturbation-aware supervision with
diverse suboptimal driving trajectories. The Reward Model is trained with
replay-derived component scores while the action-transition model remains fixed.
Further details are provided in Supp.~\ref{app:interaction_feedback}.
}

\begin{table*}[t!]
\centering
\caption{\textbf{Comparison on NAVSIM Benchmark.} 1\textcolor{black}{$\times$} Cam (single front-view camera), N\textcolor{black}{$\times$} Cam (surround-view cameras), L (LiDAR).
Best and second-best results within each method category are highlighted in \textbf{bold} and \underline{underline}, respectively.
}
\vspace{-1mm}
\label{tab:sota_navsim}
    \resizebox{0.85\textwidth}{!}{
        \begin{tabular}{l|c|c|cc|ccc|c}
            \toprule
            \textbf{Method} & \textbf{Venue} & \textbf{Sensors} 
            & \textbf{NC $\uparrow$} & \textbf{DAC $\uparrow$} 
            & \textbf{TTC $\uparrow$} & \textbf{C. $\uparrow$} 
            & \textbf{EP $\uparrow$} & \textbf{PDMS $\uparrow$} \\ 
            \midrule
            
            Human & - & - & 100 & 100 & 100 & 99.9 & 87.5 & 94.8 \\ 
            
            \midrule
            \rowcolor{gray!20}
            \multicolumn{9}{l}{\textit{VLA-based Methods}} \\
            
            AutoVLA~\citep{zhou2026autovla} 
            & NeurIPS'25 & 3\textcolor{black}{$\times$} Cam 
            & 98.4 & 95.6 & \textbf{98.0} & 99.9 & 81.9 & 89.1 \\
            
            ReCogDrive~\citep{li2025recogdrive} 
            & ICLR'26 & 3\textcolor{black}{$\times$} Cam 
            & 97.9 & 97.3 & 94.9 & 100.0 & 87.3 & 90.8 \\
            
            SpanVLA~\citep{zhou2026spanvla} 
            & arXiv'26 & 3\textcolor{black}{$\times$} Cam 
            & \textbf{99.1} & 97.1 & 95.2 & 100.0 & 86.3 & 90.3 \\
            
            LatentVLA~\citep{xie2026latentvla} 
            & arXiv'26 & 4$\times$ Cam 
            & \underline{98.9} & \underline{98.2} & 95.2 & 100.0 
            & \underline{88.2} & \underline{92.4} \\
            
            SGDrive~\citep{li2026sgdrive} 
            & CVPR'26 & 1$\times$ Cam 
            & 98.6 & 97.8 & \underline{96.2} & 100.0 & 85.8 & 91.1 \\
            
            ChainFlow-VLA~\citep{wang2026chainflow} 
            & arXiv'26 & \textcolor{black}{4$\times$} Cam 
            & 98.8 & \textbf{98.6} & 96.1 & 100.0 
            & \textbf{90.8} & \textbf{93.6} \\

            \rowcolor{gray!20}
            \multicolumn{9}{l}{\textit{World-Model-based Methods}} \\
            
            LAW~\citep{li2025law} 
            & ICLR'25 & 1$\times$ Cam 
            & 96.4 & 95.4 & 88.7 & 99.9 & 81.7 & 84.6 \\
            
            WoTE~\citep{li2025wote} 
            & ICCV'25 & 3$\times$ Cam + L 
            & 98.5 & 96.8 & 94.9 & 99.9 & 81.9 & 88.3 \\
            
            PWM~\citep{zhao2026forecasting} 
            & NeurIPS'25 & 1$\times$ Cam 
            & \underline{98.6} & 95.9 & 95.4 & 100.0 & 81.8 & 88.1 \\
            
            DriveWAM~\citep{shi2026drivewam} 
            & arXiv'26 & 1$\times$ Cam 
            & 98.3 & \underline{98.1} & 95.2 & 100.0 
            & \underline{84.3} & 90.1 \\
            
            DriveVA~\citep{liu2026driveva} 
            & ECCV'26 & 1$\times$ Cam 
            & \textcolor{black}{\textbf{99.2}} & \textcolor{black}{97.5} & \textcolor{black}{\textbf{98.7}} & 100.0 
            & \textcolor{black}{83.5} & \textcolor{black}{\underline{90.9}} \\
            
            SimWAM~\citep{zhao2026simwam} 
            & arXiv'26 & 1$\times$ Cam 
            & \textcolor{black}{98.5} & \textcolor{black}{\textbf{99.1}} & \textcolor{black}{\underline{96.1}} & \textcolor{black}{99.8} 
            & \textcolor{black}{\textbf{86.5}} & \textcolor{black}{\textbf{91.9}} \\

            \rowcolor{gray!20}
            \multicolumn{9}{l}{\textit{World-Model-Augmented VLA Methods}} \\
            
            FSDrive~\citep{zeng2026futuresightdrive} 
            & NeurIPS'25 & \textcolor{black}{6$\times$} Cam 
            & 98.2 & 93.8 & 93.3 & 99.9 & 80.1 & 85.1 \\ 
            
            DriveVLA-W0~\citep{drivevlaw0} 
            & ICLR'26 & 1\textcolor{black}{$\times$} Cam 
            & 98.7 & \textbf{99.1} & 95.3 & 99.3 & 83.3 & 90.2 \\ 
            
            ExploreVLA~\citep{sheng2026explorevla} 
            & ECCV'26 & 1$\times$ Cam 
            & 98.8 & 98.4 & 96.5 & 99.9 & 83.5 & 90.4 \\
            
            HyWorldVLA~\citep{yu2026hyworldvla} 
            & arXiv'26 & 1$\times$ Cam 
            & 98.6 & 98.9 & 95.1 & 99.3 & 84.6 & 90.6 \\
            
            DriveWorld-VLA~\citep{driveworldvla} 
            & ICML'26 & 3\textcolor{black}{$\times$} Cam 
            & 99.1 & 98.2 & 96.1 & 100.0 & 85.9 & 91.3 \\ 
            
            DynVLA~\citep{dynvla} 
            & ICML'26 & 1\textcolor{black}{$\times$} Cam 
            & 98.6 & 98.7 & 95.5 & 100.0 & 86.8 & 91.7 \\ 
            
            LWDrive~\citep{yang2026lwdrive} 
            & arXiv'26 & 4$\times$ Cam 
            & 98.8 & 98.4 & 96.2 & 99.8 
            & \underline{87.3} & 92.0 \\
            
            WCog-VLA~\citep{yan2026wcog} 
            & arXiv'26 & 6\textcolor{black}{$\times$} Cam
            & \textbf{99.4} & 98.8 & \underline{98.5} & 100.0 
            & 87.1 & \underline{92.9} \\
            
            \rowcolor{blue!10}
            \textbf{InteractVLA (Ours)} 
            & - & 1\textcolor{black}{$\times$} Cam
            & \underline{99.3} 
            & \underline{99.0} 
            & \textbf{98.7} 
            & 100.0 
            & \textbf{87.5} 
            & \textbf{93.2} \\
            
            \bottomrule
        \end{tabular}
    }
\par\vspace{18pt}
\end{table*}

\subsubsection{Stage III: Self-Improvement through Imagined Interaction}
\label{sec:interaction_optimization}

We finally use the learned transition and reward models to generate training
experience for the VLA.
We term the resulting closed-loop process
\emph{multi-step imagined interaction}.

\noindent\textbf{Multi-Step Imagined Interaction.}
Each interaction starts from a logged visual context,
$\hat{\mathbf{V}}_1=\mathbf{V}_1^{\mathrm{log}}$.
At step $t$, the VLA samples action tokens
\begin{equation}
    \hat{A}_t
    \sim
    \pi_\theta
    \left(
        \cdot\mid\hat{\mathbf{V}}_t
    \right),
\end{equation}
which are decoded into
$\hat{\tau}_t=\mathcal{D}_A(\hat{A}_t)$.
The transition pathway simultaneously predicts the corresponding transition
tokens $\hat{T}_t$.
Instead of advancing along the entire trajectory, we execute only an
initial interval $\Delta$.
The corresponding transition tokens
$\hat{T}_t^{\Delta}$ are decoded into the next visual context,
\begin{equation}
    \hat{\mathbf{V}}_{t+1}
    =
    \mathcal{D}_T
    \left(
        \hat{\mathbf{V}}_t,
        \hat{T}_t^{\Delta}
    \right).
    \label{eq:imagined_transition}
\end{equation}
The generated visual tokens directly condition the next VLA decision.
Repeating this procedure yields a sequence of actions, trajectories, and visual
contexts induced by the current policy.
For step $t$, the previously executed trajectory prefixes and current
prediction form the continuation trajectory
\begin{equation}
    \bar{\tau}_t
    =
    \left(
        \bigoplus_{j=1}^{t-1}
        \hat{\tau}_j^{[0:\Delta]}
    \right)
    \oplus
    \hat{\tau}_t,
    \label{eq:continuation}
\end{equation}
where $\oplus$ expresses all trajectory segments in the coordinate frame of the
initial observation.
The interaction-aware feedback introduced in Stage II evaluates
$\bar{\tau}_t$ under the current visual context, producing the step-level
reward $R_t$.

\noindent\textbf{Interaction Return.}
Optimizing each step independently ignores how an early action changes the
contexts and planning encountered later.
We therefore define an interaction-specific return-to-go
\begin{equation}
    G_t
    =
    \sum_{j=t}^{T}
    w_{j-t}R_j,
    \label{eq:interaction_return}
\end{equation}
where $w_{j-t}$ controls the contribution of future interaction steps.
Each action is thus optimized according to both its immediate trajectory
quality and the downstream outcomes induced by its consequences.
For each initial context, we sample $K$ imagined interactions that share
the same starting observation but evolve differently according to the sampled
action tokens.
The interaction returns are used to optimize the VLA with
GRPO~\citep{grpo}, as shown in Fig.~\ref{fig:training}.
We further employ a horizon curriculum that progressively incorporates longer-horizon interaction returns during optimization.
The complete GRPO objective and optimization details are provided in Supp.~\ref{app:grpo}.

\noindent\textbf{Joint Updating.}
During Stage III, the VLA is optimized using imagined-interaction returns, while the transition pathway and reward model continue to receive supervised updates from logged observations and replay-derived trajectory feedback, respectively.

\begin{figure}[!b]
\captionsetup{type=table}
\color{black}
\arrayrulecolor{black}
\captionsetup{font={color=black}}
\centering
\caption{\textbf{Comparison on NAVSIM v2 and NAVHARD.} We report EPDMS on NAVSIM v2 navtest and NAVHARD. PAI denotes PhysicalAI pretraining.}
\label{tab:navsim_v2_navhard}
\setlength{\tabcolsep}{1.5pt}
\small
\renewcommand{\arraystretch}{0.95}
\begin{tabular}{lccc}
\toprule
\textbf{Method}
& \textbf{Venue}
& \textbf{NAVSIM v2 $\uparrow$}
& \textbf{NAVHARD $\uparrow$} \\
\midrule
\multicolumn{4}{l}{\textit{VLA-based methods}} \\
ReCogDrive~\citep{li2025recogdrive} & ICLR'26 & 83.6 & 25.7 \\
SGDrive~\citep{li2026sgdrive} & CVPR'26 & 86.2 & 25.5 \\
DriveVLA-W0~\citep{drivevlaw0} & ICLR'26 & 86.9 & 24.4 \\
DriveWorld-VLA~\citep{driveworldvla} & ICML'26 & 86.8 & -- \\
DriveFine~\citep{dang2026drivefine} & arXiv'26 & 89.7 & 30.5 \\
CAR-VLA~\citep{chen2026carvla} & arXiv'26 & 90.3 & 35.0 \\
\midrule
\multicolumn{4}{l}{\textit{World-model-based methods}} \\
DriveLaW~\citep{xia2025drivelaw} & CVPR'26 & 88.6 & 30.6 \\
EponaV2~\citep{xu2026eponav2} & arXiv'26 & 88.9 & 36.1 \\
Metis~\citep{li2026metis} & arXiv'26 & 89.5 & 32.2 \\
PerceptDrive~\citep{liu2026perceptdrive} & arXiv'26 & 90.2 & 34.5 \\
SimWAM~\citep{zhao2026simwam} & arXiv'26 & 90.2 & 37.6 \\
4D-WAM~\citep{fu20264dwam} & arXiv'26 & 90.6 & 35.9 \\
GeoWAM (+PAI)~\citep{lu2026geowam} & arXiv'26 & 90.7 & 39.6 \\
SUV~\citep{yuan2026suv} & arXiv'26 & 91.0 & 36.9 \\
PhysWAM~\citep{parikh2026physwam} & arXiv'26 & 90.4 & 39.8 \\
VITAL~\citep{liang2026vital} & arXiv'26 & 91.1 & 38.6 \\
\midrule
\textbf{InteractVLA (Ours)} & -- & \textbf{91.7} & \textbf{41.2} \\
\bottomrule
\end{tabular}
\end{figure}

\begin{figure*}[!t]
\captionsetup{type=table}
\centering
\caption{\textbf{Comparison on Bench2Drive (CARLA).} Best and second-best results are highlighted in \textbf{bold} and \underline{underline}, respectively.}
\label{tab:bench2drive}
\setlength{\tabcolsep}{6pt}
\small
\renewcommand{\arraystretch}{0.95}
\begin{tabular}{lccccc}
\toprule
\textbf{Method}
& \textbf{Venue}
& \textbf{Driving Score $\uparrow$}
& \textbf{Success Rate (\%) $\uparrow$}
& \textbf{Efficiency $\uparrow$}
& \textbf{Comfort $\uparrow$} \\
\midrule

ORION~\citep{fu2025orion}
& ICCV'25
& 77.74 & 54.62 & 151.48 & 17.38 \\

AutoVLA~\citep{zhou2026autovla}
& NeurIPS'25
& 78.84 & 57.73 & 146.93 & \textbf{39.33} \\

SimLingo~\citep{simlingo}
& CVPR'25
& 85.07 \textcolor{black}{$\pm$ 0.95} & 67.27 \textcolor{black}{$\pm$ 2.11} & \textcolor{black}{\underline{259.23}} & 33.67 \\

PixelPilot~\citep{tang2026pixelpilot}
& ECCV'26
& 79.14 & 58.87 & 153.26 & \underline{38.01} \\

\textcolor{black}{CLEAR~\citep{shi2026clear}}
& \textcolor{black}{arXiv'26}
& \textcolor{black}{86.80} & \textcolor{black}{69.50} & \textcolor{black}{\textbf{275.40}} & \textcolor{black}{25.70} \\

\textcolor{black}{BevAD-M~\citep{b2d_holtz2026bevad}}
& \textcolor{black}{CVPR Findings'26}
& \textcolor{black}{88.11 $\pm$ 0.98} & \textcolor{black}{72.73 $\pm$ 1.98} & \textcolor{black}{--} & \textcolor{black}{--} \\

AutoMoT~\citep{huang2026automot}
& ICML'26
& 89.42 & 74.09 & -- & -- \\

AnchorVLA~\citep{liu2026anchorvla}
& arXiv'26
& 89.92 & \textbf{77.28} & 251.14 & 28.94 \\

BLUE~\citep{ling2026blue}
& EMNLP'26
& 90.58 \textcolor{black}{$\pm$ 0.12} & 76.18 \textcolor{black}{$\pm$ 0.64} & -- & -- \\

LinkVLA~\citep{wang2026unifying}
& CVPR'26
& \underline{91.01} & 74.55 & 255.84 & 34.62 \\

\midrule
\rowcolor{blue!10}
\textbf{InteractVLA}
& -
& \textbf{91.13 \textcolor{black}{$\pm$ 0.14}}
& \textcolor{black}{\underline{76.27 $\pm$ 0.67}}
& 254.60
& 37.02 \\

\bottomrule
\end{tabular}
\end{figure*}

Notably, after training, the transition pathway, transition decoder, and Reward Model
are discarded.
Inference therefore retains only the vision encoder, VLA, and action
de-tokenizer, introducing no additional transition-model or reward-model
overhead.

\section{Experiments}
\subsection{Experimental Setup}
\label{sec:experimental_setup}

\noindent\textbf{Benchmark settings.}
We evaluate InteractVLA on NAVSIM~\citep{navsim} and Bench2Drive~\citep{jia2024bench2drive}.
\textcolor{black}{Both NAVSIM and Bench2Drive evaluations include navigation instructions as conditioning inputs to the VLA policy.}
On NAVSIM, we use \texttt{navtrain} for training and \texttt{navtest} for evaluation.
\textcolor{black}{We additionally evaluate NAVSIM v2~\citep{cao2025navsimv2} on navtest and NAVHARD using EPDMS to assess generalization under more challenging evaluation settings.}
Conventional planning performance is measured by the Predictive Driver Model Score (PDMS) under the standard 4-second non-reactive simulation protocol.
PDMS jointly assesses no at-fault collisions (NC), drivable-area compliance (DAC), time-to-collision (TTC), comfort (C.), and ego progress (EP).
To assess performance across imagined interactions, we additionally conduct two successive decisions at $\Delta=1$ second intervals, each predicting a 4-second trajectory.
Concatenating the executed segment with the second planned action yields a 5-second trajectory, which is evaluated using horizon-matched replay simulation and reported separately from standard 4s PDMS.
We further evaluate closed-loop driving on Bench2Drive using Driving Score, Success Rate, Efficiency, and Comfort, following the standard protocol. \textcolor{black}{We report the mean and standard deviation of Driving Score and Success Rate over three independent evaluation runs with different CARLA random seeds.} Ablation studies are conducted on \textcolor{black}{NAVSIM, unless otherwise stated}.
Training details are provided in Supp.~\ref{app:training_details}.

\begin{table*}[t]
\centering

\begin{minipage}[t]{0.25\textwidth}
    \centering
    \caption{\textbf{Continued planning.}}
    \label{tab:continue}
    \label{tab:planning_interaction}
    
    \resizebox{\textwidth}{!}{
    \begin{tabular}{l|>{\columncolor{gray!20}}c}
        \toprule
        \textbf{Method}
        & \textbf{5s PDMS $\uparrow$} \\
        \midrule
        Human
        & 90.6 ($\downarrow$4.2) \\
        
        DynVLA
        & 79.9 ($\downarrow$11.8) \\
        
        \textbf{InteractVLA}
        & \textbf{88.3 ($\downarrow$4.9)} \\
        \bottomrule
    \end{tabular}
    }
\end{minipage}
\hfill
%
\begin{minipage}[t]{0.42\textwidth}
    \centering
    \caption{\textbf{Ablation of the main components.}}
    \label{tab:ablation_main}
    
    \resizebox{\textwidth}{!}{
    \begin{tabular}{l|>{\columncolor{gray!20}}c|>{\columncolor{gray!20}}c}
        \toprule
        \textbf{Variant}
        & \textbf{4s PDMS $\uparrow$}
        & \textbf{5s PDMS $\uparrow$} \\
        \midrule
        w/o Obs. Adapt.
        & 93.0 ($\downarrow$0.2)
        & 87.6 ($\downarrow$0.7) \\
        
        w/o Int.-Aware Fdbk.
        & 90.2 ($\downarrow$3.0)
        & 81.4 ($\downarrow$6.9) \\
        
        w/o Return-to-Go
        & 91.9 ($\downarrow$1.3)
        & 83.1 ($\downarrow$5.2) \\
        \bottomrule
    \end{tabular}
    }
\end{minipage}
\hfill
%
\begin{minipage}[t]{0.25\textwidth}
    \centering
    \caption{\textbf{Ablation of feedback.}}
    \label{tab:ablation_feedback}
    
    \resizebox{\textwidth}{!}{
    \begin{tabular}{l|>{\columncolor{gray!20}}c}
        \toprule
        \textbf{Feedback}
        & \textbf{5s PDMS $\uparrow$} \\
        \midrule
        Replay only
        & 81.4 ($\downarrow$6.9) \\
        
        Learned only
        & 84.9 ($\downarrow$3.4) \\
        
        Fixed fusion
        & 86.5 ($\downarrow$1.8) \\
        \bottomrule
    \end{tabular}
    }
\end{minipage}

\end{table*}

\subsection{Main Results}
\noindent\textbf{\textcolor{black}{NAVSIM}.} 
Table~\ref{tab:sota_navsim} compares InteractVLA with recent VLA-, world-model-, and world-model-augmented VLA methods on NAVSIM v1.
InteractVLA achieves {93.2 PDMS}, outperforming DynVLA, LWDrive, and DriveWorld-VLA by 1.5, 1.2, and 1.9 points, respectively, and improving over WCog-VLA despite using only a single front-view camera.
It also achieves strong safety and progress metrics, including {98.7 TTC} and {87.5 EP}.
These results show that imagined interaction improves planning quality while preserving effective driving progress.
\textcolor{black}{We further evaluate InteractVLA on NAVSIM v2 navtest and NAVHARD using EPDMS, comparing it with representative recent driving methods, with an emphasis on VLA- and world-model-based approaches. As shown in Table~\ref{tab:navsim_v2_navhard}, InteractVLA achieves 91.7 EPDMS on NAVSIM v2 and 41.2 EPDMS on NAVHARD, outperforming the baselines on both benchmarks. These results demonstrate the competitiveness of InteractVLA under more challenging planning settings.}

\noindent\textbf{Bench2Drive.}
As shown in Table~\ref{tab:bench2drive}, InteractVLA achieves the highest Driving Score of 91.13 and \textcolor{black}{the second-highest} Success Rate of 76.27\%, while maintaining competitive efficiency and comfort.
\textcolor{black}{Further analysis across five driving skills shows consistent improvements after imagined-interaction optimization, particularly in overtaking and give-way scenarios (Supp.~\ref{app:driving_skills}).}
\textcolor{black}{These results} indicate that interaction experience generated during training transfers effectively to sequential decision-making, helping the policy adapt to states induced by its own actions and the evolving traffic environment.

\subsection{Planning through Continued Imagined Interaction}
\textcolor{black}{To evaluate continued planning, we execute the first 1-s segment of the predicted trajectory and condition the next decision on the resulting imagined observation, yielding a 5s planning horizon. For a fair comparison, we adapt DynVLA to predict action-conditioned transitions, allowing both methods to generate their own imagined observations under the same evaluation protocol. As shown in Table~\ref{tab:planning_interaction}, InteractVLA achieves 88.3 PDMS, outperforming DynVLA by 8.4 points. Its performance decreases by only 4.9 points relative to standard 4s planning, compared with 11.8 points for DynVLA and 4.2 points for the human reference. Furthermore, controlled comparisons of architecture and training strategy confirm the complementary contributions of our Asymmetric Dual Transformer and imagined-interaction optimization (Supp.~\ref{app:fairness_comparison}). These results demonstrate improved planning robustness under policy-induced future states.}


\ifdefined\CVPRCompact\else
\begin{figure*}[t]
    \centering
    \includegraphics[width=\linewidth]{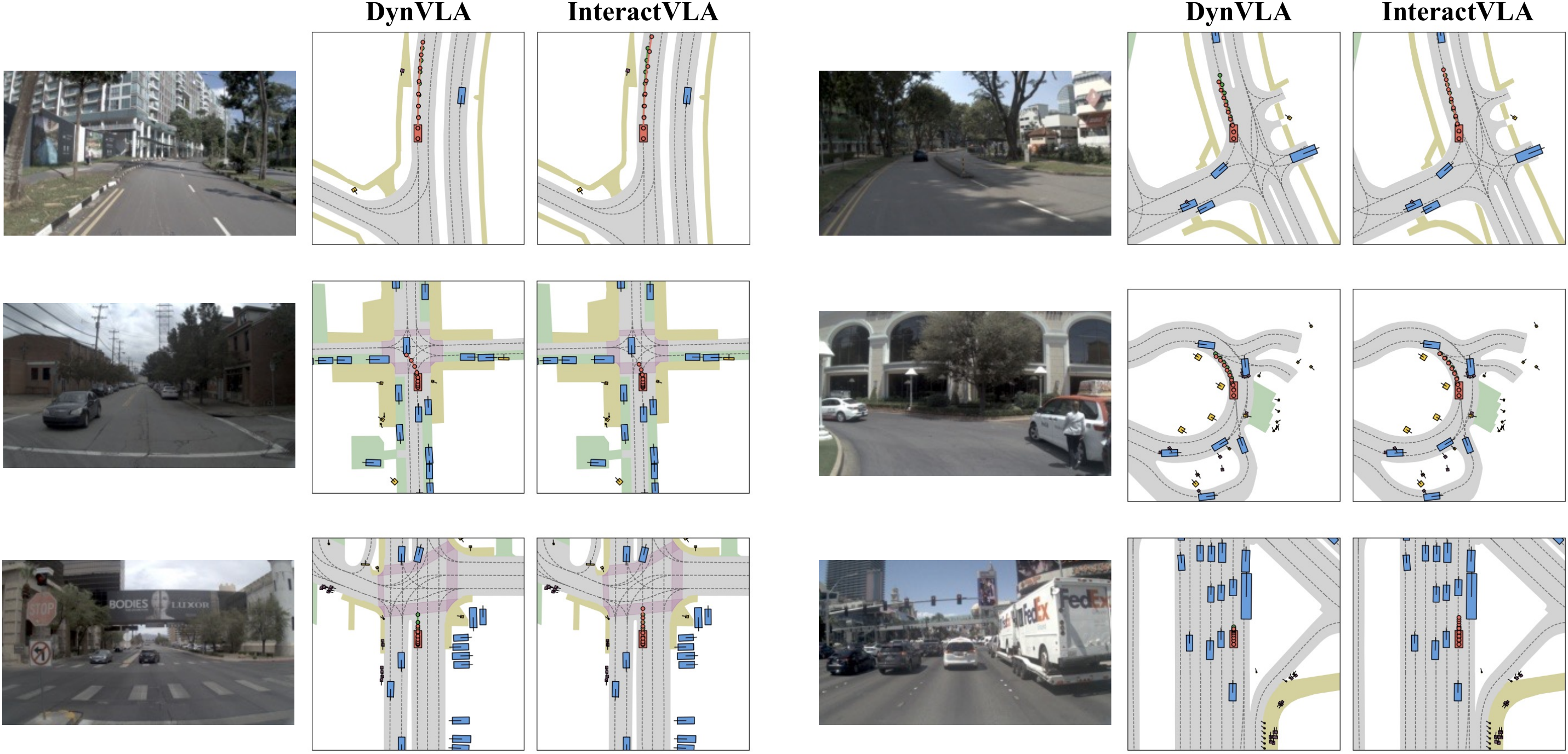}
    \caption{
        \textbf{Qualitative comparison between DynVLA and InteractVLA.} Representative driving scenes and the corresponding predicted ego trajectories are visualized in BEV. InteractVLA exhibits more consistent trajectory prediction across diverse interactive driving scenarios.
    }
    \label{fig:vis}
\end{figure*}

\fi

\subsection{Ablation Studies}

\noindent \textbf{Components Analysis.} Table~\ref{tab:ablation_main} validates the contribution of each component.
Removing interaction-aware feedback causes the largest degradation, especially under continued planning (88.3$\rightarrow$81.4), showing that conventional replay-based evaluation limits learning once imagined scenes diverge from logged traffic.
Without return-to-go, the model still retains relatively strong 4s performance (91.9) but drops markedly at 5s (83.1), indicating that step-wise \mbox{optimization} improves short-horizon planning but fails to account for downstream consequences.
Observation adaptation provides a smaller yet consistent gain, mainly improving robustness to reconstructed observations.
Further ablations on module updates and analysis of imagined-state quality are provided in Supp.~\ref{app:module_updates} and Supp.~\ref{app:imagined_state_quality}, respectively.

\noindent \textbf{Interaction-Aware Feedback.}
Table~\ref{tab:ablation_feedback} compares different feedback strategies for continued planning.
Replay-based feedback performs worst, reflecting its limited reliability once imagined observations diverge from logged traffic.
Learned feedback improves the 5s PDMS, while combining the two further improves performance.
The proposed adaptive fusion achieves the best result, supporting the use of observation correspondence to balance replay-based and learned feedback.

{\color{black}
\noindent \textbf{Rollout Diversity and Error Accumulation.}
We further investigate the trade-off between training-data diversity and prediction-error accumulation as the interaction horizon increases (Supp.~\ref{sec:rollout_tradeoff}). Under identical ground-truth actions, self-conditioned prediction PSNR decreases from 23.14 to 18.39 dB over four steps, while ground-truth-conditioned prediction remains around 23 dB. Meanwhile, trajectory diversity increases from 0.36 to 4.58 m as the training interaction horizon extends from one to four steps. Together with the diminishing performance gains in Supp. Fig.~\ref{fig:interaction_horizon}, these results motivate our default three-step interaction horizon, balancing diverse imagined experiences against accumulating prediction errors and computational cost.
\par}

\ifdefined\CVPRCompact
\subsection{Qualitative Visualization}
Qualitative comparisons are provided in Supp.~\ref{sec:visualization}.
\else
\subsection{Qualitative Visualization}
\label{sec:visualization}
We further visualize representative interaction-intensive scenarios in Fig.~\ref{fig:vis}. 
Compared with DynVLA, InteractVLA produces more consistent trajectories when responding to surrounding traffic and road geometry, such as at intersections, in dense traffic, and on curved roads. 
These scenarios require the policy to continually adapt its decisions to an evolving environment rather than relying only on the current observation. 
By learning from action-conditioned scene evolution, InteractVLA is exposed to states and consequences induced by its own behavior, leading to more reliable planning under interactive conditions. 
These qualitative results further support imagined interaction as an effective mechanism for policy self-improvement beyond fixed offline demonstrations.

\fi

\FloatBarrier
\section{Conclusion}
\label{sec:conclusion}
We presented \textbf{InteractVLA}, a framework for self-improving autonomous driving through imagined interaction.
InteractVLA converts action-conditioned future prediction into policy-dependent training experience, supported by efficient transition modeling, interaction-aware feedback, and multi-step policy optimization.
Experiments on NAVSIM and Bench2Drive demonstrate strong standard planning performance and improved continued planning under policy-induced future states.
These results highlight imagined interaction as a promising direction for enabling driving policies to learn from the consequences of their own behavior.
\label{interactvla:main-end}

\FloatBarrier
\clearpage
\endgroup

{\small
\bibliographystyle{ieeenat_fullname}
\bibliography{iclr2027_conference}

@String(CVPR = {CVPR})

@String(ICCV = {ICCV})

@String(ECCV = {ECCV})

@String(NeurIPS = {NeurIPS})

@String(ICML = {ICML})

@String(ICLR = {ICLR})

@String(AAAI = {AAAI})

@article{zhai2023rethinking,
  title={Rethinking the Open-Loop Evaluation of End-to-End Autonomous Driving in nuScenes},
  author={Zhai, Jiang-Tian and Feng, Ze and Du, Jinhao and Mao, Yongqiang and Liu, Jiang-Jiang and Tan, Zichang and Zhang, Yifu and Ye, Xiaoqing and Wang, Jingdong},
  journal={arXiv preprint arXiv:2305.10430},
  year={2023}
}

@inproceedings{ross2011reduction,
  title={A reduction of imitation learning and structured prediction to no-regret online learning},
  author={Ross, St{\'e}phane and Gordon, Geoffrey and Bagnell, Drew},
  booktitle={AISTATS},
  pages={627--635},
  year={2011},
}

@inproceedings{wu2022tcp,
 title={Trajectory-guided control prediction for end-to-end autonomous driving: a simple yet strong baseline}, 
 author={Penghao Wu and Xiaosong Jia and Li Chen and Junchi Yan and Hongyang Li and Yu Qiao},
 booktitle={NeurIPS},
 year={2022},
}

@inproceedings{hu2023_uniad,
 title={Planning-oriented autonomous driving}, 
 author={Yihan Hu and Jiazhi Yang and Li Chen and Keyu Li and Chonghao Sima and Xizhou Zhu and Siqi Chai and Senyao Du and Tianwei Lin and Wenhai Wang and Lewei Lu and Xiaosong Jia and Qiang Liu and Jifeng Dai and Yu Qiao and Hongyang Li},
 booktitle={CVPR},
 year={2023},
}

@inproceedings{jia2023driveadapter,
  title={DriveAdapter: Breaking the Coupling Barrier of Perception and Planning in End-to-End Autonomous Driving},
  author={Jia, Xiaosong and Gao, Yulu and Chen, Li and Yan, Junchi and Liu, Patrick Langechuan and Li, Hongyang},
  booktitle={ICCV},
  year={2023},
}

@inproceedings{jiang2023vad,
  title={VAD: Vectorized Scene Representation for Efficient Autonomous Driving},
  author={Jiang, Bo and Chen, Shaoyu and Xu, Qing and Liao, Bencheng and Chen, Jiajie and Zhou, Helong and Zhang, Qian and Liu, Wenyu and Huang, Chang and Wang, Xinggang},
  booktitle={ICCV},
  year={2023},
}

@article{hu2023gaia,
  title={Gaia-1: A generative world model for autonomous driving},
  author={Hu, Anthony and Russell, Lloyd and Yeo, Hudson and Murez, Zak and Fedoseev, George and Kendall, Alex and Shotton, Jamie and Corrado, Gianluca},
  journal={arXiv preprint arXiv:2309.17080},
  year={2023}
}

@inproceedings{zheng2024occworld,
  title={{OccWorld}: Learning a 3d occupancy world model for autonomous driving},
  author={Zheng, Wenzhao and Chen, Weiliang and Huang, Yuanhui and Zhang, Borui and Duan, Yueqi and Lu, Jiwen},
  booktitle={ECCV},
  pages={55--72},
  year={2024},
}

@inproceedings{navsim,
  title={{NAVSIM}: Data-Driven Non-Reactive Autonomous Vehicle Simulation and Benchmarking},
  author={Dauner, Daniel and Hallgarten, Marcel and Li, Tianyu and Weng, Xinshuo and Huang, Zhiyu and Yang, Zetong and Li, Hongyang and Gilitschenski, Igor and Ivanovic, Boris and Pavone, Marco and Geiger, Andreas and Chitta, Kashyap},
  booktitle={NeurIPS},
  volume={37},
  pages={28706--28719},
  year={2024}
}

@inproceedings{drivevlm,
  title={{DriveVLM}: The Convergence of Autonomous Driving and Large Vision-Language Models},
  author={Tian, Xiaoyu and Gu, Junru and Li, Bailin and Liu, Yicheng and Wang, Yang and Zhao, Zhiyong and Zhan, Kun and Jia, Peng and Lang, Xianpeng and Zhao, Hang},
  booktitle={CoRL},
  volume={270},
  pages={4698--4726},
  year={2025}
}

@inproceedings{wang2025omnidrive,
  title={{OmniDrive}: A holistic vision-language dataset for autonomous driving with counterfactual reasoning},
  author={Wang, Shihao and Yu, Zhiding and Jiang, Xiaohui and Lan, Shiyi and Shi, Min and Chang, Nadine and Kautz, Jan and Li, Ying and Alvarez, Jose M},
  booktitle={CVPR},
  pages={22442--22452},
  year={2025},
}

@inproceedings{li2025law,
  title={Enhancing end-to-end autonomous driving with latent world model},
  author={Li, Yingyan and Fan, Lue and He, Jiawei and Wang, Yuqi and Chen, Yuntao and Zhang, Zhaoxiang and Tan, Tieniu},
  booktitle={ICLR},
  volume={2025},
  pages={42942--42959},
  year={2025}
}

@inproceedings{diffdrive,
  title={{DiffusionDrive}: Truncated diffusion model for end-to-end autonomous driving},
  author={Liao, Bencheng and Chen, Shaoyu and Yin, Haoran and Jiang, Bo and Wang, Cheng and Yan, Sixu and Zhang, Xinbang and Li, Xiangyu and Zhang, Ying and Zhang, Qian and others},
  booktitle={CVPR},
  pages={12037--12047},
  year={2025}
}

@inproceedings{opendrivevla,
  title={{OpenDriveVLA}: Towards End-to-End Autonomous Driving with Large Vision Language Action Model},
  author={Zhou, Xingcheng and Han, Xuyuan and Yang, Feng and Ma, Yunpu and Tresp, Volker and Knoll, Alois},
  booktitle={AAAI},
  volume={40},
  pages={13782--13790},
  year={2026}
}

@article{emma,
  title={Emma: End-to-end multimodal model for autonomous driving},
  author={Hwang, Jyh-Jing and Xu, Runsheng and Lin, Hubert and Hung, Wei-Chih and Ji, Jingwei and Choi, Kristy and Huang, Di and He, Tong and Covington, Paul and Sapp, Benjamin and others},
  journal={arXiv preprint arXiv:2410.23262},
  year={2024}
}

@inproceedings{simlingo,
  title={{SimLingo}: Vision-only closed-loop autonomous driving with language-action alignment},
  author={Renz, Katrin and Chen, Long and Arani, Elahe and Sinavski, Oleg},
  booktitle={CVPR},
  pages={11993--12003},
  year={2025}
}

@article{pifast,
  title={Fast: Efficient action tokenization for vision-language-action models},
  author={Pertsch, Karl and Stachowicz, Kyle and Ichter, Brian and Driess, Danny and Nair, Suraj and Vuong, Quan and Mees, Oier and Finn, Chelsea and Levine, Sergey},
  journal={arXiv preprint arXiv:2501.09747},
  year={2025}
}

@inproceedings{li2025recogdrive,
  title={{ReCogDrive}: A Reinforced Cognitive Framework for End-to-End Autonomous Driving},
  author={Li, Yongkang and Xiong, Kaixin and Guo, Xiangyu and Li, Fang and Yan, Sixu and Xu, Gangwei and Zhou, Lijun and Chen, Long and Sun, Haiyang and Wang, Bing and Ma, Kun and Chen, Guang and Ye, Hangjun and Liu, Wenyu and Wang, Xinggang},
  booktitle={ICLR},
  volume={2026},
  pages={157518--157556},
  year={2026}
}

@inproceedings{zhou2026autovla,
  title={{AutoVLA}: A vision-language-action model for end-to-end autonomous driving with adaptive reasoning and reinforcement fine-tuning},
  author={Zhou, Zewei and Cai, Tianhui and Zhao, Seth and Zhang, Yun and Huang, Zhiyu and Zhou, Bolei and Ma, Jiaqi},
  booktitle={NeurIPS},
  volume={38},
  pages={31725--31761},
  year={2025}
}

@inproceedings{chen2025drivinggpt,
  title={{DrivingGPT}: Unifying driving world modeling and planning with multi-modal autoregressive transformers},
  author={Chen, Yuntao and Wang, Yuqi and Zhang, Zhaoxiang},
  booktitle={ICCV},
  pages={26890--26900},
  year={2025},
}

@inproceedings{li2026driver1,
  title={{Drive-R1}: Bridging reasoning and planning in vlms for autonomous driving with reinforcement learning},
  author={Li, Yue and Tian, Meng and Zhu, Dechang and Zhu, Jiangtong and Lin, Zhenyu and Xiong, Zhiwei and Zhao, Xinhai},
  booktitle={AAAI},
  volume={40},
  pages={6708--6716},
  year={2026}
}

@inproceedings{cao2025navsimv2,
  title={Pseudo-Simulation for Autonomous Driving},
  author={Cao, Wei and Hallgarten, Marcel and Li, Tianyu and Dauner, Daniel and Gu, Xunjiang and Wang, Caojun and Miron, Yakov and Aiello, Marco and Li, Hongyang and Gilitschenski, Igor and Ivanovic, Boris and Pavone, Marco and Geiger, Andreas and Chitta, Kashyap},
  booktitle={CoRL},
  volume={305},
  pages={4709--4722},
  year={2025}
}

@inproceedings{dynvla,
  title={{DynVLA}: Learning World Dynamics for Action Reasoning in Autonomous Driving},
  author={Shang, Shuyao and Zhan, Bing and Yan, Yunfei and Wang, Yuqi and Li, Yingyan and An, Yasong and Wang, Xiaoman and Liu, Jierui and Hou, Lu and Fan, Lue and Zhang, Zhaoxiang and Tan, Tieniu},
  booktitle={ICML},
  volume={306},
  pages={110028--110045},
  year={2026}
}

@inproceedings{vlaworld,
  title={Learning Vision-Language-Action World Models for Autonomous Driving},
  author={Wang, Guoqing and Tang, Pin and Ren, Xiangxuan and Zhao, Guodongfang and Feng, Bailan and Ma, Chao},
  booktitle={CVPR Findings},
  year={2026}
}

@inproceedings{drivevlaw0,
  title={{DriveVLA-W0}: World models amplify data scaling law in autonomous driving},
  author={Li, Yingyan and Shang, Shuyao and Liu, Weisong and Zhan, Bing and Wang, Haochen and Wang, Yuqi and Chen, Yuntao and Wang, Xiaoman and An, Yasong and Tang, Chufeng and others},
  booktitle={ICLR},
  volume={2026},
  pages={7890--7911},
  year={2026}
}

@inproceedings{driveworldvla,
  title={{DriveWorld-VLA}: Unified Latent-Space World Modeling with Vision--Language--Action for Autonomous Driving},
  author={Jia, Feiyang and Liu, Lin and Song, Ziying and Jia, Caiyan and Ye, Hangjun and Hao, Xiaoshuai and Chen, Long},
  booktitle={ICML},
  volume={306},
  pages={51836--51856},
  year={2026}
}

@inproceedings{adr1,
  title={{AD-R1}: Closed-loop reinforcement learning for end-to-end autonomous driving with impartial world models},
  author={Yan, Tianyi and Tang, Tao and Gui, Xingtai and Li, Yongkang and Zheng, Jiasen and Huang, Weiyao and Kong, Lingdong and Han, Wencheng and Zhou, Xia and Zhang, Xueyang and others},
  booktitle={CVPR Findings},
  pages={1085--1095},
  year={2026}
}

@article{grpo,
  title={Deepseekmath: Pushing the limits of mathematical reasoning in open language models},
  author={Shao, Zhihong and Wang, Peiyi and Zhu, Qihao and Xu, Runxin and Song, Junxiao and Bi, Xiao and Zhang, Haowei and Zhang, Mingchuan and Li, YK and Wu, Yang and others},
  journal={arXiv preprint arXiv:2402.03300},
  year={2024}
}

@article{cosmos3,
  title={Cosmos 3: Omnimodal World Models for Physical AI},
  author={{NVIDIA}},
  journal={arXiv preprint arXiv:2606.02800},
  year={2026}
}

@inproceedings{wang2024drivedreamer,
  title={{DriveDreamer}: Towards Real-world-driven World Models for Autonomous Driving},
  author={Wang, Xiaofeng and Zhu, Zheng and Huang, Guan and Chen, Xinze and Zhu, Jiagang and Lu, Jiwen},
  booktitle={ECCV},
  pages={55--72},
  year={2024},
}

@inproceedings{wang2024drivewm,
  title={Driving into the future: Multiview visual forecasting and planning with world model for autonomous driving},
  author={Wang, Yuqi and He, Jiawei and Fan, Lue and Li, Hongxin and Chen, Yuntao and Zhang, Zhaoxiang},
  booktitle={CVPR},
  pages={14749--14759},
  year={2024},
}

@inproceedings{gao2024vista,
  title={{VISTA}: A generalizable driving world model with high fidelity and versatile controllability},
  author={Gao, Shenyuan and Yang, Jiazhi and Chen, Li and Chitta, Kashyap and Qiu, Yihang and Geiger, Andreas and Zhang, Jun and Li, Hongyang},
  booktitle={NeurIPS},
  volume={37},
  pages={91560--91596},
  year={2024}
}

@inproceedings{li2025wote,
  title={End-to-end driving with online trajectory evaluation via bev world model},
  author={Li, Yingyan and Wang, Yuqi and Liu, Yang and He, Jiawei and Fan, Lue and Zhang, Zhaoxiang},
  booktitle={ICCV},
  pages={27137--27146},
  year={2025},
}

@inproceedings{zheng2025world4drive,
  title={World4drive: End-to-end autonomous driving via intention-aware physical latent world model},
  author={Zheng, Yupeng and Yang, Pengxuan and Xing, Zebin and Zhang, Qichao and Zheng, Yuhang and Gao, Yinfeng and Li, Pengfei and Zhang, Teng and Xia, Zhongpu and Jia, Peng and others},
  booktitle={ICCV},
  pages={28632--28642},
  year={2025},
}

@article{zhou2026drivedreamerpolicy,
  title={{DriveDreamer-Policy}: A geometry-grounded world-action model for unified generation and planning},
  author={Zhou, Yang and Wang, Xiaofeng and Shao, Hao and Wang, Letian and Zhao, Guosheng and Shao, Jiangnan and Zhu, Jiagang and Yu, Tingdong and Zhu, Zheng and Huang, Guan and others},
  journal={arXiv preprint arXiv:2604.01765},
  year={2026}
}

@article{liu2026uniworldvla,
  title={{Uni-World VLA}: Interleaved world modeling and planning for autonomous driving},
  author={Liu, Qiqi and Xu, Huan and Li, Jingyu and Sun, Bin and Hao, Zhihui and She, Dangen and Zhu, Xiatian and Zhang, Li},
  journal={arXiv preprint arXiv:2603.27287},
  year={2026}
}

@inproceedings{hafner2019learning,
  title={Learning latent dynamics for planning from pixels},
  author={Hafner, Danijar and Lillicrap, Timothy and Fischer, Ian and Villegas, Ruben and Ha, David and Lee, Honglak and Davidson, James},
  booktitle={ICML},
  pages={2555--2565},
  year={2019},
}

@inproceedings{hafner2019dream,
  title={Dream to control: Learning behaviors by latent imagination},
  author={Hafner, Danijar and Lillicrap, Timothy and Ba, Jimmy and Norouzi, Mohammad},
  booktitle={ICLR},
  year={2020}
}

@article{hafner2023mastering,
  title={Mastering diverse domains through world models},
  author={Hafner, Danijar and Pasukonis, Jurgis and Ba, Jimmy and Lillicrap, Timothy},
  journal={arXiv preprint arXiv:2301.04104},
  year={2023}
}

@article{jiang2025irl,
  title={{IRL-VLA}: Training an vision-language-action policy via reward world model},
  author={Jiang, Anqing and Gao, Yu and Wang, Yiru and Sun, Zhigang and Wang, Shuo and Heng, Yuwen and Sun, Hao and Tang, Shichen and Zhu, Lijuan and Chai, Jinhao and others},
  journal={arXiv preprint arXiv:2508.06571},
  year={2025}
}

@article{zhan2026brainwam,
  title={{BrainWAM}: Action-Space Coordination of Semantic Priors and Predictive Dynamics for Autonomous Driving},
  author={Zhan, Bing and Shang, Shuyao and Lu, Shuo and Xu, Yuan and Wang, Zhao and Wang, Yida and Zhang, Xueyang and Zhan, Kun and Gu, Jiahao},
  journal={arXiv preprint arXiv:2608.12854},
  year={2026}
}

@article{kaelbling1996reinforcement,
  title={Reinforcement learning: A survey},
  author={Kaelbling, Leslie Pack and Littman, Michael L and Moore, Andrew W},
  journal={JAIR},
  volume={4},
  pages={237--285},
  year={1996}
}

@inproceedings{zeng2026futuresightdrive,
  title={{FutureSightDrive}: Thinking visually with spatio-temporal cot for autonomous driving},
  author={Zeng, Shuang and Chang, Xinyuan and Xie, Mengwei and Liu, Xinran and Bai, Yifan and Pan, Zheng and Xu, Mu and Wei, Xing},
  booktitle={NeurIPS},
  volume={38},
  pages={74992--75011},
  year={2025}
}

@inproceedings{zhao2026forecasting,
  title={From forecasting to planning: Policy world model for collaborative state-action prediction},
  author={Zhao, Zhida and Fu, Talas and Wang, Yifan and Wang, Lijun and Lu, Huchuan},
  booktitle={NeurIPS},
  volume={38},
  pages={149231--149257},
  year={2025}
}

@article{zhou2026spanvla,
  title={{SpanVLA}: Efficient Action Bridging and Learning from Negative-Recovery Samples for Vision-Language-Action Model},
  author={Zhou, Zewei and Yang, Ruining and Qi, Xuewei and Guo, Yiluan and Chen, Sherry X and Feng, Tao and Pistunova, Kateryna and Shen, Yishan and Su, Lili and Ma, Jiaqi},
  journal={arXiv preprint arXiv:2604.19710v1},
  year={2026}
}

@article{xie2026latentvla,
  title={{LatentVLA}: Efficient Vision-Language Models for Autonomous Driving via Latent Action Prediction},
  author={Xie, Chengen and Sun, Bin and Li, Tianyu and Wu, Junjie and Hao, Zhihui and Lang, XianPeng and Li, Hongyang},
  journal={arXiv preprint arXiv:2601.05611v1},
  year={2026}
}

@inproceedings{li2026sgdrive,
    author    = {Li, Jingyu and Wu, Junjie and Hu, Dongnan and Huang, Xiangkai and Sun, Bin and Hao, Zhihui and Lang, Xianpeng and Zhu, Xiatian and Zhang, Li},
    title     = {{SGDrive}: Scene-to-Goal Hierarchical World Cognition for Autonomous Driving},
    booktitle = {CVPR},
    year      = {2026},
    pages     = {4032-4042}
}

@article{wang2026chainflow,
  title={{ChainFlow-VLA}: Causal Flow Planning with Vision-Language Models},
  author={Wang, Xiyang and Wang, Xinlin and Zhou, Tingguang and Chen, Gong and Gui, Xingtai and Xu, Zhi and Wu, Xiaolei and Tan, Feiyang and Zhou, Hangning and Yang, Mu},
  journal={arXiv preprint arXiv:2605.23270},
  year={2026}
}

@inproceedings{sheng2026explorevla,
  title={{ExploreVLA}: Dense world modeling and exploration for end-to-end autonomous driving},
  author={Sheng, Zihao and Ye, Xin and Luo, Jingru and Chen, Sikai and Ren, Liu},
  booktitle={ECCV},
  pages={266--284},
  year={2026},
}

@article{yu2026hyworldvla,
  title={{HyWorldVLA}: A Vision-Language-Action Model with Hybrid World Modeling for Autonomous Driving},
  author={Yu, Quanfu and Wu, Xian and Xu, Hao and Ma, Liulong},
  journal={arXiv preprint arXiv:2607.20988},
  year={2026}
}

@article{yang2026lwdrive,
  title={{LWDrive}: Layer-Wise World-Model-Guided Vision-Language Model Planning for Autonomous Driving},
  author={Yang, Chen and Wei, Yuhao and Xu, Ze and Zou, Ziheng and Liang, Shuang and Ouyang, Delin and Qi, Lingfeng and Li, Jie and Li, Guofa},
  journal={arXiv preprint arXiv:2606.29879},
  year={2026}
}

@article{yan2026wcog,
  title={{WCog-VLA}: A Dual-Level World-Cognitive Vision-Language-Action Model for End-to-End Autonomous Driving},
  author={Yan, Xuerun and Lian, Zhexi and Zhang, Nuoheng and Fang, Shiyu and Wang, Haoran and Lv, Chen and Hu, Jia and Song, Binyang},
  journal={arXiv preprint arXiv:2607.08375},
  year={2026}
}

@article{shi2026drivewam,
  title={{DriveWAM}: Video Generative Priors Enable Scalable World-Action Modeling for Autonomous Driving},
  author={Shi, Chen and Xu, Jinrui and Shi, Shaoshuai and Sheng, Kehua and Zhang, Bo and Jiang, Li},
  journal={arXiv preprint arXiv:2605.28544},
  year={2026}
}

@inproceedings{liu2026driveva,
  title={{DriveVA}: Video action models are zero-shot drivers},
  author={Liu, Mengmeng and Zhang, Diankun and Liu, Jiuming and Cui, Jianfeng and Xie, Hongwei and Chen, Guang and Ye, Hangjun and Yang, Michael Ying and Nex, Francesco and Cheng, Hao},
  booktitle={ECCV},
  pages={315--335},
  year={2026},
}

@article{zhao2026simwam,
  title={{SimWAM}: A Simple World Action Model for End-to-End Autonomous Driving},
  author={Zhao, Zongchuang and Zhou, Xin and Xu, Tianyang and Sun, Zhengyang and Zhou, Kaixuan and Wu, Yu and Li, Honglin and Liang, Dingkang and Bai, Xiang},
  journal={arXiv preprint arXiv:2608.07468v5},
  year={2026}
}

@inproceedings{jia2024bench2drive,
  title={{Bench2Drive}: Towards multi-ability benchmarking of closed-loop end-to-end autonomous driving},
  author={Jia, Xiaosong and Yang, Zhenjie and Li, Qifeng and Zhang, Zhiyuan and Yan, Junchi},
  booktitle={NeurIPS},
  volume={37},
  pages={819--844},
  year={2024}
}

@inproceedings{tang2026pixelpilot,
  title={{PixelPilot}: Scalable Vision-Language-Action Models for End-to-End Autonomous Driving},
  author={Tang, Pin and Wang, Guoqing and Ren, Xiangxuan and Wang, Zhongdao and Zhao, Guodongfang and Feng, Bailan and Ma, Chao},
  booktitle={ECCV},
  pages={465--484},
  year={2026},
}

@inproceedings{fu2025orion,
  title={{ORION}: A holistic end-to-end autonomous driving framework by vision-language instructed action generation},
  author={Fu, Haoyu and Zhang, Diankun and Zhao, Zongchuang and Cui, Jianfeng and Liang, Dingkang and Zhang, Chong and Zhang, Dingyuan and Xie, Hongwei and Wang, Bing and Bai, Xiang},
  booktitle={ICCV},
  pages={24823--24834},
  year={2025},
}

@inproceedings{huang2026automot,
  title={{AutoMoT}: A unified vision-language-action model with asynchronous mixture-of-transformers for end-to-end autonomous driving},
  author={Huang, Wenhui and Zhang, Songyan and Huang, Qihang and Wang, Zhidong and Mao, Zhiqi and Chua, Collister and Chen, Zhan and Chen, Long and Lv, Chen},
  booktitle={ICML},
  volume={306},
  pages={48312--48326},
  year={2026}
}

@inproceedings{ling2026blue,
  title={{BLUE}: Toward Better Language Use in Efficient Vision-Language-Action Models for Autonomous Driving},
  author={Ling, George and Yang, Lijin and Yang, Hao and Huang, Zhongzhan},
  booktitle={EMNLP},
  year={2026}
}

@article{liu2026anchorvla,
  title={{AnchorVLA}: Bridging Discrete Decisions and Continuous Trajectories for Vision-Language-Action Planning},
  author={Liu, Qi and Li, Yabei and Wang, Hongsong and Zhang, Heng and He, Lei},
  journal={arXiv preprint arXiv:2607.03182},
  year={2026}
}

@inproceedings{wang2026unifying,
    author    = {Wang, Xinyang and Liu, Qian and Ding, Wenjie and Yang, Zhao and Li, Wei and Liu, Chang and Li, Bailin and Zhan, Kun and Lang, Xianpeng and Chen, Wei},
    title     = {Unifying Language-Action Understanding and Generation for Autonomous Driving},
    booktitle = {CVPR},
    year      = {2026},
    pages     = {25193-25203}
}

@article{b2d_zimmerlin2024tfpp,
  author = {J. Zimmerlin and J. Beisswenger and B. Jaeger and A. Geiger and K. Chitta},
  title = {Hidden Biases of End-to-End Driving Datasets},
  journal = {arXiv preprint arXiv:2412.09602},
  year = {2024}
}

@article{shi2026clear,
  title = {CLEAR: Closed-Loop Reinforcement Learning at Scale for End-to-End Autonomous Driving},
  author = {Yunxiao Shi and Hong Cai and Mohammad Ghavamzadeh and Fatih Porikli},
  journal = {arXiv preprint arXiv:2607.02841},
  year = {2026}
}

@article{zhang2026worldactioncritic,
  title = {World Action Critic (WAC) Model: Joint Foresight and Criticism for Policy Learning},
  author = {Xiangteng Zhang and Haoyuan Liu and Yang Guan and Jingliang Duan and Yao Lyu and Tao Zhang and Shuai Zhang and Kehua Sheng and Bo Zhang and Shengbo Eben Li},
  journal = {arXiv preprint arXiv:2610.22825},
  year = {2026}
}

@inproceedings{xia2025drivelaw,
  title = {{DriveLaW}: Unifying Planning and Video Generation in a Latent Driving World},
  author = {Tianze Xia and Yongkang Li and Lijun Zhou and Jingfeng Yao and Kaixin Xiong and Haiyang Sun and Bing Wang and Kun Ma and Guang Chen and Hangjun Ye and Wenyu Liu and Xinggang Wang},
  booktitle = {CVPR},
  pages = {39701--39712},
  year = {2026}
}

@article{chen2026carvla,
  title = {{CAR-VLA}: Complexity-Aware and Risk-Adaptive Reasoning for Autonomous Driving},
  author = {Xiaolei Chen and Zhuolin He and Yuxuan Liang and Xu Li and Haotian Chen and Fan Shi and Mengyang Zhao and Wenjuan Meng and Zisheng Chen and Zhihao Zhu and Zhounan Jin and Hengli Wang and Qingfan Wang and Jiamei Liang and Bin Li and Xiangyang Xue},
  journal = {arXiv preprint arXiv:2609.34387},
  year = {2026}
}

@article{fu20264dwam,
  title = {{4D-WAM}: 4D Consistent World Modeling for Autonomous Driving},
  author = {Jiacheng Fu and Yibo Yuan and Meng Tian and Yue Li and Jiangtong Zhu and Jianhua Han and Yueyi Zhang and Jianwu Fang and Jianru Xue and Hang Xu and Zhiwei Xiong},
  journal = {arXiv preprint arXiv:2608.10107},
  year = {2026}
}

@article{parikh2026physwam,
  title = {{PhysWAM}: Physically Consistent World Action Model for Autonomous Driving},
  author = {Dhruv Parikh and Fengcheng Yu and Quankai Gao and Jiawei Yang and Junjie Ye and Maulik Bhatt and Thang Vu and Charles Ochoa and Rowan McAllister and Igor Vasiljevic and Rajgopal Kannan and Viktor Prasanna and Vitor Guizilini and Yue Wang},
  journal = {arXiv preprint arXiv:2609.37970},
  year = {2026}
}

@article{liang2026vital,
  title = {{VITAL}: From Visual Motion to Precise Action},
  author = {Ao Liang and Youquan Liu and Mingxiao Li and Wei Chow and Lingdong Kong and Yue Liao and Dongyue Lu and Yu Yang and Wei Yin and Runnan Chen},
  journal = {arXiv preprint arXiv:2610.20604},
  year = {2026}
}

@article{b2d_jia2025drivetrans,
  author = {X. Jia and J. You and Z. Zhang and J. Yan},
  title = {{DriveTransformer}: Unified Transformer for Scalable End-to-End Autonomous Driving},
  journal = {arXiv preprint arXiv:2503.07656},
  year = {2025}
}

@inproceedings{b2d_li2025hydranext,
  author = {Z. Li and S. Wang and S. Lan and Z. Yu and Z. Wu and J. M. Alvarez},
  title = {{Hydra-NeXt}: Robust Closed-Loop Driving with Open-Loop Training},
  booktitle = {ICCV},
  pages = {27305--27314},
  year = {2025}
}

@inproceedings{b2d_tang2025hipad,
  author = {Y. Tang and Z. Xu and Z. Meng and E. Cheng},
  title = {{HiP-AD}: Hierarchical and Multi-Granularity Planning with Deformable Attention for Autonomous Driving in a Single Decoder},
  booktitle = {ICCV},
  pages = {25605--25615},
  year = {2025}
}

@article{b2d_yasarla2026gero,
  author = {R. Yasarla and D. Hegde and S. Han and others},
  title = {Generative Scenario Rollouts for End-to-End Autonomous Driving},
  journal = {arXiv preprint arXiv:2601.11475},
  year = {2026}
}

@article{b2d_liu2026r2se,
  author = {H. Liu and T. Li and H. Yang and L. Chen and C. Wang and K. Guo and H. Tian and H. Li and H. Li and C. Lv},
  title = {Reinforced Refinement with Self-Aware Expansion for End-to-End Autonomous Driving},
  journal = {IEEE Transactions on Pattern Analysis and Machine Intelligence},
  year = {2026}
}

@article{b2d_du2026dell,
  author = {J. Du and Y. Song and Y. Zhao and X. Pan and J. Lian and Y. Lu and L. Wang and C. Liu and Q. Chen},
  title = {Deconfounded Lifelong Learning for Autonomous Driving via Dynamic Knowledge Spaces},
  journal = {arXiv preprint arXiv:2603.14354},
  year = {2026}
}

@article{b2d_gao2026takevla,
  author = {Y. Gao and D. Liu and Q. Zhang and Y. Zheng and H. Tian and G. Li and H. Ye and L. Chen and D. Ding and D. Zhao},
  title = {Learning from Mistakes: Post-Training for Driving VLA with Takeover Data},
  journal = {arXiv preprint arXiv:2603.14972},
  year = {2026}
}

@article{b2d_yang2026criticvla,
  author = {L. Yang and J. Huang and Z. Huang and S. Liu and H. Yang},
  title = {Judge, Then Drive: A Critic-Centric Vision Language Action Framework for Autonomous Driving},
  journal = {arXiv preprint arXiv:2604.27366},
  year = {2026}
}

@inproceedings{b2d_holtz2026bevad,
  author = {Holtz, David and Hanselmann, Niklas and Doll, Simon and Cordts, Marius and Schiele, Bernt},
  title = {What Matters for Scalable and Robust Learning in End-to-End Driving Planners?},
  booktitle = {CVPR Findings},
  pages = {931--941},
  year = {2026}
}

@article{dang2026drivefine,
  title={{DriveFine}: Refining-Augmented Masked Diffusion {VLA} for Precise and Robust Driving},
  author={Dang, Chenxu and Ang, Sining and Li, Yongkang and Tian, Haochen and Wang, Jie and Li, Guang and Ye, Hangjun and Ma, Jie and Chen, Long and Wang, Yan},
  journal={arXiv preprint arXiv:2602.14577},
  year={2026}
}

@article{xu2026eponav2,
  title={{EponaV2}: Driving World Model with Comprehensive Future Reasoning},
  author={Xu, Jiawei and Zhong, Zhizhou and Shu, Zhijian and Jia, Mingkai and Li, Mingxiao and Bian, Jia-Wang and Zhang, Qian and Zhang, Kaicheng and Xie, Jin and Yang, Jian and Yin, Wei},
  journal={arXiv preprint arXiv:2605.14696},
  year={2026}
}

@article{li2026metis,
  title={{Metis}: A Generalizable and Efficient World-Action Model for Autonomous Driving and Urban Navigation},
  author={Li, Jingyu and Liu, Zhe and Hu, Dongnan and Wu, Junjie and Ma, Zipei and Wu, Wenxiao and Han, Chao and Hao, Zhihui and Liu, Zhikang and Zhan, Kun and Deng, Jiankang and Zhu, Xiatian and Zhang, Li},
  journal={arXiv preprint arXiv:2606.15869},
  year={2026}
}

@article{liu2026perceptdrive,
  title={{PerceptDrive}: Perception Prior World-Action Modeling with Adaptive Expert Routing for End-to-End Autonomous Driving},
  author={Liu, Yushan and Lv, Tianxiong and Wang, Bohua and Fan, Hangqi and Zhao, Chenxu and Zheng, He and Zhong, Xuchang and Xie, Yifan and Zhao, Congyang and Liao, Zhihao and Luo, Leigang and Cai, Yang and Zhang, Xiao-Ping and Ding, Wenbo},
  journal={arXiv preprint arXiv:2607.20175},
  year={2026}
}

@article{lu2026geowam,
  title={{GeoWAM}: Visual Geometry World Action Models for Autonomous Driving},
  author={Lu, Yiren and Ye, Xin and Liu, Jiaming and Jacobson, Philip and Yao, Jin and Chen, Yi-chung and Merino, Liam and Kurra, Dhruva Dixith and Cai, Min and Lampo, Tom and Yin, Yu and Guo, Danhua and Yaman, Burhan},
  journal={arXiv preprint arXiv:2608.23486v3},
  year={2026}
}

@article{yuan2026suv,
  title={{SUV}: Future Scene Understanding as Video Generation for End-to-End Driving},
  author={Yuan, Yibo and Fu, Jiacheng and Zhu, Jiangtong and Li, Yi and Han, Jianhua and Tian, Meng and Liu, Zhuohan and Xiong, Zhiwei and Xu, Hang and Fang, Jianwu and Xue, Jianru},
  journal={arXiv preprint arXiv:2608.03084},
  year={2026}
}
}

\clearpage
\raggedbottom
\makeatletter
\setlength{\@dblfptop}{0pt}
\setlength{\@dblfpsep}{12pt plus 2pt minus 2pt}
\makeatother
\appendix
\maketitlesupplementary
\label{interactvla:supplement-start}

\section{Overall}

\S\ref{sec:supp_dataset_metric} describes the evaluation protocols for NAVSIM v1, NAVSIM v2, and Bench2Drive. \S\ref{sec:supp_impl} details how we encode transitions, score imagined trajectories, and update the policy with GRPO.
\S\ref{sec:appendix_more_exp} examines how planning performance changes during Stage~III, how reliably the transition and reward models support continued planning, and how training in imagination compares with simulator-based optimization.
\S\ref{app:vis} illustrates failure cases and alternative rollouts from the same scene. \S\ref{sec:additional_related_work} discusses related end-to-end driving methods and driving VLAs.

\subsection{Training-Time Policy Self-Improvement}

A policy trained solely on fixed offline demonstrations sees the consequences of the expert's actions. If the expert yields at an intersection, the log records what happens after yielding, even if the current policy would enter too early.
In Stage~III, the logs supply initial scenes and supervision. InteractVLA generates rollouts \emph{online during training} with the current policy, building on model-based RL~\citep{hafner2019dream}. From that same intersection, one rollout may yield while another enters the path of cross traffic. The imagined continuation can thus expose a near collision absent from the demonstration.
When early entry receives a lower interaction-aware return than yielding, the GRPO update favors the safer decision (Alg.~\ref{alg:imagined_grpo}). The updated policy generates the next batch, which can reveal failures it still makes.
We call this process \emph{training-time self-improvement}. Fig.~\ref{fig:grpo_policy_improvement} tracks planning performance across five policy checkpoints. The deployed policy has fixed parameters.

\section{Datasets and Evaluation Metrics}
\label{sec:supp_dataset_metric}

We evaluate InteractVLA on NAVSIM v1~\citep{navsim}, NAVSIM v2~\citep{cao2025navsimv2}, and
Bench2Drive~\citep{jia2024bench2drive}, which provide complementary
non-reactive and closed-loop evaluation protocols.

\subsection{NAVSIM v1}

NAVSIM v1~\citep{navsim} is built on nuPlan driving data and evaluates planning
through non-reactive simulation.
Following the standard protocol, we report results under the 4s planning
setting using the Predictive Driver Model Score (PDMS).

PDMS consists of five components:
No At-Fault Collision (NC), Drivable Area Compliance (DAC),
Ego Progress (EP), Time-to-Collision (TTC), and Comfort (C).
The final score is computed as
\begin{equation}
    \mathrm{PDMS}
    =
    \mathrm{NC}\cdot\mathrm{DAC}\cdot
    \frac{
        5\,\mathrm{EP}
        +
        5\,\mathrm{TTC}
        +
        2\,\mathrm{C}
    }{12}.
\end{equation}

\newcommand{\suppheading}[1]{\par\addvspace{0.65\baselineskip}\phantomsection\noindent\textbf{#1}\enspace}
\suppheading{No At-Fault Collision (NC).}
NC measures whether the simulated ego trajectory causes an at-fault collision.
Collisions with active road users receive the strongest penalty, collisions
with static objects receive a softer penalty, and collision-free trajectories
obtain the maximum score.

\suppheading{Drivable Area Compliance (DAC).}
DAC measures whether the ego vehicle remains within the drivable area during
simulation.
A trajectory receives full credit if the ego footprint stays inside the
drivable region and zero otherwise.

\suppheading{Ego Progress (EP).}
EP measures how much progress the ego vehicle makes along the intended route.
The achieved progress is normalized by the safe progress estimated by the
PDM-Closed planner, rewarding trajectories that advance effectively without
sacrificing safety.

\suppheading{Time-to-Collision (TTC).}
TTC evaluates whether the planned ego motion enters an unsafe configuration
with surrounding traffic.
The ego state is projected forward and checked for potential collisions within
a predefined temporal horizon.
A trajectory receives a penalty if the predicted time-to-collision falls below
the safety threshold.

\suppheading{Comfort (C).}
Comfort evaluates trajectory smoothness using vehicle dynamics including
longitudinal and lateral acceleration, yaw rate, yaw acceleration, and jerk.
A trajectory receives full credit when these quantities remain within the
benchmark-defined comfort bounds.

All component scores are normalized to [0,1] when computing PDMS; for consistency with the benchmark convention, we report the scores multiplied by 100 in the tables.

In addition to the standard 4s evaluation, we also report a 5s continuation
setting.
The policy continues planning from a state induced by its preceding decision,
and the resulting trajectory is evaluated using the same PDMS metrics.
This setting is used to assess planning quality under successive
policy-induced states.

\subsection{NAVSIM v2}
NAVSIM v2~\citep{cao2025navsimv2} evaluates planning with the Extended Predictive Driver Model Score (EPDMS). Building on the NAVSIM v1 PDMS, EPDMS also accounts for lane keeping, compliance with driving direction and traffic lights, and the consistency of vehicle motion across successive plans. For example, two plans can each be smooth in isolation yet imply an abrupt change in acceleration when the policy replans. The extended comfort term captures this discrepancy.

We report results separately on the standard navtest split and the more challenging NAVHARD split. As shown in Table~\ref{tab:navsim_v2_navhard}, InteractVLA achieves 91.7 EPDMS on navtest and 41.2 on NAVHARD.

\subsection{Bench2Drive}

Bench2Drive~\citep{jia2024bench2drive} is a CARLA-based closed-loop benchmark
covering diverse interactive driving scenarios.
We follow the official evaluation protocol and report Driving Score (DS),
Success Rate (SR), Efficiency, and Comfort.

\suppheading{Driving Score (DS).}
Driving Score combines route completion with penalties for driving infractions.
For each route, the completed route percentage is multiplied by penalties
associated with events such as collisions, red-light violations, and other
traffic-rule violations.
The final score is averaged over all evaluation routes.

\suppheading{Success Rate (SR).}
Success Rate measures the percentage of routes completed successfully without
major infractions:
\begin{equation}
    \mathrm{SR}
    =
    \frac{
        N_{\mathrm{success}}
    }{
        N_{\mathrm{total}}
    }
    \times 100\%.
\end{equation}

\suppheading{Efficiency.}
Efficiency measures whether the ego vehicle maintains reasonable driving
progress relative to surrounding traffic.
The benchmark compares ego speed with the average speed of nearby vehicles at
multiple checkpoints along the route and averages the resulting ratios.

\suppheading{Comfort.}
Comfort evaluates driving smoothness from vehicle dynamics such as
acceleration, yaw motion, and jerk.
The trajectory is divided into temporal segments, and a segment is considered
comfortable when the corresponding dynamic quantities remain within the
benchmark-defined bounds.
The final score is the percentage of comfortable segments.

\section{More Implementation Details}
\label{sec:supp_impl}

\subsection{Training Details}
\label{app:training_details}

InteractVLA is initialized from the Emu3-based
DriveVLA-W0~\citep{drivevlaw0} and trained on 32 NVIDIA A100
40GB GPUs using AdamW and bfloat16 mixed precision.
Actions are represented with the FAST tokenizer~\citep{pifast}, while each
1-second observation transition is encoded by eight discrete
tokens from a 128-entry codebook.
The pretrained transition tokenizer is kept frozen throughout
the three-stage training pipeline.

In Stage~I, the action and transition branches are jointly
optimized with learning rates of $10^{-4}$ and
$2\times10^{-4}$, respectively, and a transition-loss weight
of $\lambda_T=0.5$.
In Stage~II, the learned feedback model is implemented as a
two-layer temporal Transformer with a hidden dimension of 512.
We collect eight imagined interaction chains per scene from
10,000 training scenes and fit the feedback model for three
epochs with a learning rate of $10^{-4}$.

In Stage~III, group-relative policy optimization uses
$K=8$ interaction chains per initial observation, sampled
with temperature $1.0$ and top-$p=0.95$.
The action branch is optimized with a learning rate of
$5\times10^{-6}$ and a cosine schedule with 500 warm-up steps.
For the interaction-horizon curriculum, the 6-second return
term is initially disabled for 500 steps and then linearly
increased to its full weight over the next 500 steps.
During conventional evaluation, only the action branch is
retained; the transition branch is used for continued planning
in imagination.

\subsection{Transition Token Extraction}
\label{sec:supp_transition_token}

Following DynVLA~\citep{dynvla}, we pretrain a discrete transition tokenizer to
extract compact representations of scene changes between consecutive
observations.
Given two adjacent observations $O_t$ and $O_{t+1}$, we first patchify them
into visual sequences and feed them into a Transformer-based transition
encoder.
Since visual changes in driving arise from both ego motion and the motion of
surrounding traffic, we decouple the transition representation into
\emph{ego-centric} and \emph{environment-centric} components.

Specifically, two sets of learnable queries,
$Q_{\mathrm{ego}}$ and $Q_{\mathrm{env}}$, aggregate the encoded features into
continuous transition representations,
\begin{equation}
    \left(
        E_t^{\mathrm{ego}},
        E_t^{\mathrm{env}}
    \right)
    =
    \mathcal{E}_T
    \left(
        O_t,
        O_{t+1};
        Q_{\mathrm{ego}},
        Q_{\mathrm{env}}
    \right).
\end{equation}
We maintain separate vector-quantization codebooks
$\mathcal{C}_{\mathrm{ego}}$ and $\mathcal{C}_{\mathrm{env}}$ for the two
branches.
Each continuous representation is assigned to its nearest codebook entry,
producing discrete ego-centric and environment-centric transition tokens.
The final transition-token target is obtained by concatenating the two sets,
\begin{equation}
    T_t^{*}
    =
    \left[
        T_t^{\mathrm{ego}},
        T_t^{\mathrm{env}}
    \right].
    \label{eq:supp_transition_token}
\end{equation}
This discrete bottleneck provides a compact representation of the scene
evolution from $O_t$ to $O_{t+1}$.

To ensure that the learned tokens capture scene dynamics rather than static
appearance, the tokenizer is trained by reconstructing the future state
conditioned on the current observation and the quantized transition
representation.
Following DynVLA~\citep{dynvla}, we additionally regularize the ego-centric
tokens with the relative ego motion between consecutive frames, encouraging
them to explicitly encode viewpoint changes caused by the ego vehicle.
The same transition representation is also used to reconstruct the future
image and BEV representation, providing cross-view consistency supervision for
environment dynamics.

The overall tokenizer objective is
\begin{equation}
    \mathcal{L}_{\mathrm{tok}}
    =
    \mathcal{L}_{\mathrm{rec}}^{\mathrm{img}}
    +
    \lambda_{\mathrm{bev}}
    \mathcal{L}_{\mathrm{rec}}^{\mathrm{bev}}
    +
    \lambda_{\mathrm{vq}}
    \mathcal{L}_{\mathrm{VQ}}
    +
    \lambda_{\mathrm{ego}}
    \mathcal{L}_{\mathrm{ego}},
    \label{eq:supp_transition_token_loss}
\end{equation}
where $\mathcal{L}_{\mathrm{rec}}^{\mathrm{img}}$ and
$\mathcal{L}_{\mathrm{rec}}^{\mathrm{bev}}$ denote future image and BEV
reconstruction losses, $\mathcal{L}_{\mathrm{VQ}}$ is the standard
vector-quantization objective, and $\mathcal{L}_{\mathrm{ego}}$ supervises the
ego-centric representation with relative ego motion.

After pretraining, the transition tokenizer and decoder are kept fixed.
For each pair of consecutive logged observations, the tokenizer extracts
$T_t^*$ as the supervision target for the transition pathway described in the
main paper.
During imagined interaction, the transition pathway predicts these discrete
tokens directly from the current visual context and action representations,
without access to the future observation.

\subsection{Interaction-Aware Feedback Modeling}
\label{app:interaction_feedback}

We provide additional implementation details of the Reward Model introduced in
Sec.~\ref{sec:interaction_feedback}, including supervision construction,
transition-feature aggregation, model architecture, training objectives, and
visual correspondence.

\noindent\textbf{Supervision Construction.}
We construct Reward-Model training data using model-generated rollouts produced
by a fixed action-transition model.
Each rollout starts from a logged observation and contains three successive
planning steps.
At step $t$, the VLA samples action tokens $\hat{A}_t$, which are decoded by
$\mathcal{D}_A$ into a 4s trajectory $\hat{\tau}_t$ represented by eight
relative motion increments at 0.5-s intervals.
The transition pathway predicts the corresponding transition tokens, which are
decoded deterministically to obtain the visual context for the next planning
step.

We execute the first $\Delta=1$\,s of each preceding trajectory and compose it
with the current 4s prediction.
This yields continuation trajectories with horizons of 4, 5, and 6 seconds:
\begin{equation}
\begin{aligned}
\bar{\tau}_{1}
    &= \hat{\tau}_{1},\\
\bar{\tau}_{2}
    &= \hat{\tau}_{1}^{[0:\Delta]}
       \oplus \hat{\tau}_{2},\\
\bar{\tau}_{3}
    &= \hat{\tau}_{1}^{[0:\Delta]}
       \oplus \hat{\tau}_{2}^{[0:\Delta]}
       \oplus \hat{\tau}_{3},
\end{aligned}
\label{eq:app_feedback_trajectories}
\end{equation}
where $\oplus$ transforms and concatenates trajectory segments in the
coordinate frame of the initial observation.
The three trajectories are evaluated using the NAVSIM replay evaluator with a
simulation interval of 0.1\,s and horizon-matched metric caches.
All evaluations share the same initial scene anchor.

For each valid rollout, we retain the transition representations together with
the replay-derived NC and TTC scores for the three horizons.
We process up to $10{,}000$ eligible training scenes and sample eight rollouts
per scene.
Rollouts with incomplete predictions or missing metric-cache coverage are
discarded.

{\color{black}
\noindent\textbf{Perturbation-Aware Supervision.}
To improve reward estimation across diverse driving behaviors, we augment the
training data with four types of trajectory perturbations: speed reduction,
speed increase, yaw deviation, and unnecessary stops. These perturbations
introduce suboptimal trajectories with varying safety, progress, and motion
characteristics. We evaluate the perturbed trajectories using the replay-based
evaluator to obtain supervision signals. By incorporating both original and
perturbed trajectories, the Reward Model learns to distinguish driving behaviors
of different quality, improving its reliability beyond expert-like demonstrations.
\par}

\noindent\textbf{Trajectory-Aligned Transition Representations.}
The Reward Model operates on the final normalized hidden states of the
transition pathway before projection to transition-token logits.
At each planning step, these states contain four groups of $N=8$ transition
tokens corresponding to four successive one-second intervals.
We average the tokens within each interval,
\begin{equation}
\mathbf{z}_{t,j}
=
\frac{1}{N}
\sum_{n=1}^{N}
\mathbf{h}_{t,j,n},
\qquad
j\in\{1,2,3,4\},
\label{eq:app_transition_pooling}
\end{equation}
where $\mathbf{h}_{t,j,n}\in\mathbb{R}^{D}$ denotes the $n$-th transition
hidden state of interval $j$ at planning step $t$.

To align the transition representations with the continuation trajectories in
Eq.~\ref{eq:app_feedback_trajectories}, we construct
\begin{equation}
\begin{aligned}
\mathbf{Z}_{4}
    &= [\mathbf{z}_{1,1:4}],\\
\mathbf{Z}_{5}
    &= [\mathbf{z}_{1,1},
        \mathbf{z}_{2,1:4}],\\
\mathbf{Z}_{6}
    &= [\mathbf{z}_{1,1},
        \mathbf{z}_{2,1},
        \mathbf{z}_{3,1:4}].
\end{aligned}
\label{eq:app_feedback_features}
\end{equation}
Each resulting sequence therefore contains one transition feature per second of
the evaluated trajectory.

\noindent\textbf{Reward Model Architecture.}
Each transition feature is projected to a 512-dimensional embedding and
augmented with a sinusoidal encoding of its interval-end time.
The resulting sequence is processed by a two-layer Transformer encoder with
eight attention heads, a feed-forward dimension of 1536, GELU activations, and
a dropout rate of 0.1.
We use pre-layer normalization and allow full attention across all valid
trajectory intervals.

The final valid representation is passed through layer normalization and a
two-layer MLP with dimensions $512\!\rightarrow\!256\!\rightarrow\!2$ and a
SiLU activation.
The two outputs estimate the NC and TTC component scores:
\begin{equation}
\mathbf{q}_{H,\mathrm{rm}}
=
\sigma\!\left(
    f_{\phi}(\mathbf{Z}_{H},\mathbf{t}_{H})
\right),
\qquad H\in\{4,5,6\},
\label{eq:app_reward_prediction}
\end{equation}
where $\mathbf{t}_{H}=(1,\ldots,H)$ denotes the interval-end times.
Both outputs lie in $[0,1]$; the TTC output represents compliance with the TTC
criterion rather than a collision time in seconds.

\noindent\textbf{Reward Model Training.}
Let $\ell_H^{m}$ denote the predicted logit for component $m$ at horizon $H$,
and $y_H^{m}$ its replay-derived target.
We optimize
\begin{equation}
\begin{aligned}
\mathcal{L}_{\mathrm{RM}}
=
\mathbb{E}_{\mathcal{D}_{\mathrm{RM}}}
\Bigg[
\frac{1}{3}
\sum_{H\in\{4,5,6\}}
\Big(
&
\mathcal{L}_{\mathrm{BCE}}
(\ell_H^{\mathrm{NC}},y_H^{\mathrm{NC}})
\\
+{}&
\mathcal{L}_{\mathrm{SL1}}
(\sigma(\ell_H^{\mathrm{TTC}}),y_H^{\mathrm{TTC}})
\Big)
\Bigg].
\end{aligned}
\label{eq:app_reward_loss}
\end{equation}
Binary cross-entropy is applied directly to the numerical NC targets returned
by the evaluator, while Smooth-$L_1$ with transition parameter 1 is used for
TTC.
All horizons and both components are weighted equally.

\textcolor{black}{The training data include both original imagined trajectories and
perturbed trajectories, providing supervision across a broader range of driving
behaviors and trajectory quality.}
Only the Reward Model parameters $\phi$ are optimized in this stage; the
action-transition model remains fixed and its transition features are cached
before training.
We train the Reward Model for three epochs using a learning rate of
$10^{-4}$, weight decay of $0.01$, a batch size of 64 rollouts per device, and
gradient accumulation over two steps.

\noindent\textbf{Visual Correspondence.}
Interaction-aware feedback combines replay-based and Reward-Model estimates
according to the correspondence between the generated visual context and its
logged counterpart.
Let $\hat{v}_{t,i}$ and $v^{\mathrm{log}}_{t,i}$ denote the visual-token
indices at grid position $i$, and let $\mathbf{e}(v)$ denote the corresponding
embedding in the frozen visual-tokenizer codebook.
We compute
\begin{equation}
s_t
=
\left[
\operatorname{clip}_{[0,1]}
\left(
\frac{1}{M}
\sum_{i=1}^{M}
\frac{
1+\cos\!\left(
\mathbf{e}(\hat{v}_{t,i}),
\mathbf{e}(v^{\mathrm{log}}_{t,i})
\right)
}{2}
\right)
\right]^{\gamma},
\label{eq:app_visual_correspondence}
\end{equation}
where $M$ denotes the number of visual tokens and $\gamma=1$ in our default
configuration.
The same correspondence weight is used for NC and TTC.
The initial planning step uses the logged observation and therefore retains the
replay score directly.

\noindent\textbf{Reward Aggregation.}
For $m\in\{\mathrm{NC},\mathrm{TTC}\}$, replay and Reward-Model estimates are
combined using Eq.~\ref{eq:interaction_feedback}.
DAC, EP, and Comfort retain the corresponding replay-evaluator outputs.
The step-level reward is therefore
\begin{equation}
R_t
=
\tilde q_t^{\mathrm{NC}}\,
q_{t,\mathrm{rep}}^{\mathrm{DAC}}
\frac{
5q_{t,\mathrm{rep}}^{\mathrm{EP}}
+
5\tilde q_t^{\mathrm{TTC}}
+
2q_{t,\mathrm{rep}}^{\mathrm{C}}
}{12}.
\label{eq:app_hybrid_reward}
\end{equation}
All component scores and $R_t$ lie in $[0,1]$.
For the initial 4s prediction, we use the original replay reward.
Interaction-aware fusion is applied to the subsequent 5s and 6s continuation
trajectories, where the generated visual context may deviate from logged
traffic.

\begin{algorithm*}[t]
\caption{\textbf{Self-Improvement through Multi-Step Imagined Interaction}}
\label{alg:imagined_grpo}
\small
\KwIn{Logged sequence $\{\mathbf{V}_t^{\mathrm{log}}\}_{t=1}^{T}$; VLA $\pi_{\theta}$; transition pathway $\mathcal{T}$; action decoder $\mathcal{D}_A$; transition decoder $\mathcal{D}_T$; interaction-aware evaluator $\mathcal{R}$; interaction horizon $T$; group size $K$; execution interval $\Delta$}
\KwOut{Updated VLA $\pi_{\theta}$}
\ForEach{optimization iteration}{
    Freeze behavior-model snapshot $\theta_{\mathrm{old}} \leftarrow \theta$\;
    \algstage{1. Generate and evaluate multi-step imagined interactions}
    \For{$k=1,\ldots,K$}{
        Initialize $\hat{\mathbf{V}}_{1,k} \leftarrow \mathbf{V}^{\mathrm{log}}_1$\;
        \For{$t=1,\ldots,T$}{
            Jointly generate action and transition tokens: $(\hat{A}_{t,k},\hat{T}_{t,k}) \leftarrow \mathrm{InteractVLA}(\hat{\mathbf{V}}_{t,k};\theta_{\mathrm{old}})$\;
            Decode trajectory: $\hat{\tau}_{t,k} \leftarrow \mathcal{D}_A(\hat{A}_{t,k})$\;
            Construct continuation trajectory: $\bar{\tau}_{t,k} \leftarrow (\bigoplus_{j=1}^{t-1}\hat{\tau}_{j,k}^{[0:\Delta]}) \oplus \hat{\tau}_{t,k}$\;
            Compute interaction-aware reward: $R_{t,k} \leftarrow \mathcal{R}(\hat{\mathbf{V}}_{t,k},\mathbf{V}_t^{\mathrm{log}},\bar{\tau}_{t,k})$\;
            \If{$t<T$}{Generate next imagined observation: $\hat{\mathbf{V}}_{t+1,k} \leftarrow \mathcal{D}_T(\hat{\mathbf{V}}_{t,k},\hat{T}_{t,k}^{\Delta})$\;}
        }
    }
    \algstage{2. Propagate feedback across interaction steps}
    \For{$t=1,\ldots,T$}{
        \For{$k=1,\ldots,K$}{Compute interaction return: $G_{t,k} \leftarrow \sum_{j=t}^{T} w_{j-t} R_{j,k}$\;}
    }
    \algstage{3. Compute group-relative advantages}
    \For{$t=1,\ldots,T$}{Normalize returns across the $K$ interaction chains: $\textcolor{black}{\mathrm{Adv}_{t,k}} \leftarrow \frac{G_{t,k}-\operatorname{mean}_{k}(G_{t,k})}{\operatorname{std}_{k}(G_{t,k})+\epsilon}$\;}
    \algstage{4. Optimize with imagined and logged experience}
    Update $\pi_{\theta}$ with the clipped GRPO objective using $\{\hat{A}_{t,k},\textcolor{black}{\mathrm{Adv}_{t,k}}\}_{t,k}$\;
    Update the transition pathway with logged transition supervision and the reward model with replay-derived trajectory feedback\;
}
\end{algorithm*}

\subsection{GRPO Optimization}
\label{app:grpo}
Algorithm~\ref{alg:imagined_grpo} summarizes the complete Stage-III
optimization procedure.
Starting from the same logged context, we sample multiple imagined interactions,
propagate feedback across interaction steps through the return-to-go, and
optimize the action-token policy using group-relative advantages.


\noindent\textbf{Interaction Sampling.}
For each logged initial context, we sample $K$ imagined interactions from the
current policy.
All interactions share the same initial visual context but evolve differently
through stochastic action-token sampling.
At interaction step $t$, the $k$-th rollout samples action tokens
$\hat{A}_{t,k}$, which are decoded into
\begin{equation}
\hat{\tau}_{t,k}
=
\mathcal{D}_A(\hat{A}_{t,k}).
\end{equation}
The transition pathway then generates the next visual context, which conditions
the subsequent VLA decision.

Each step receives the interaction-aware reward $R_{t,k}$ defined above.
To account for downstream consequences, we compute the interaction return
\begin{equation}
G_{t,k}
=
\sum_{j=t}^{T}
w_{j-t}R_{j,k},
\label{eq:supp_interaction_return}
\end{equation}
where $T$ is the interaction horizon and $w_{j-t}$ controls the contribution of
future rewards. We set $w_0=0.6$, $w_1=0.3$, and $w_2=0.1$.
This weighting emphasizes immediate trajectory quality while preserving
credit assignment from downstream consequences, whose uncertainty increases
with the imagined interaction horizon.

\noindent\textbf{Group-Relative Advantage.}
For interaction step $t$, we normalize the returns across the $K$ rollouts:
\begin{equation}
\textcolor{black}{\mathrm{Adv}_{t,k}
=
\frac{G_{t,k}-\mu_t}{\sigma_t+\epsilon}.}
\label{eq:supp_group_advantage}
\end{equation}
where
\begin{equation}
\mu_t
=
\frac{1}{K}\sum_{k=1}^{K}G_{t,k},
\qquad
\sigma_t
=
\sqrt{
\frac{1}{K}
\sum_{k=1}^{K}
(G_{t,k}-\mu_t)^2
}.
\end{equation}
This group-relative formulation compares different behaviors generated from
the same initial driving context without requiring a learned value function.

\noindent\textbf{Policy Objective.}
GRPO directly optimizes the sampled action-token sequences.
Let $a_{t,k,n}$ denote the $n$-th token of $\hat{A}_{t,k}$.
We define the token-level probability ratio
\begin{equation}
\rho_{t,k,n}(\theta)
=
\frac{
\pi_{\theta}
\left(
a_{t,k,n}
\mid
\hat{\mathbf{V}}_{t,k},
a_{t,k,<n}
\right)
}{
\pi_{\theta_{\mathrm{old}}}
\left(
a_{t,k,n}
\mid
\hat{\mathbf{V}}_{t,k},
a_{t,k,<n}
\right)
}.
\end{equation}
The clipped GRPO objective is
\begin{equation}
\begin{aligned}
\mathcal{L}_{\mathrm{GRPO}}
={}&-\frac{1}{K}\sum_{k=1}^{K}\sum_{t=1}^{T}
\frac{1}{|\hat{A}_{t,k}|}\sum_n \\
&\min\bigg(\rho_{t,k,n}(\theta)\textcolor{black}{\mathrm{Adv}_{t,k}},\\
&\quad\operatorname{clip}\big(\rho_{t,k,n}(\theta),
1-\epsilon_{\mathrm{clip}},1+\epsilon_{\mathrm{clip}}\big)
\textcolor{black}{\mathrm{Adv}_{t,k}}\bigg).
\end{aligned}
\label{eq:supp_grpo}
\end{equation}
All action tokens generated at the same interaction step share the corresponding
interaction-level advantage.
GRPO therefore optimizes the discrete action-token policy, while the decoded
trajectory determines the resulting state transition and reward.

\noindent\textbf{Optimization Schedule.}
We employ the horizon curriculum described in the main paper, starting from
shorter imagined interactions and progressively increasing the interaction
horizon.
During GRPO optimization, gradients from
$\mathcal{L}_{\mathrm{GRPO}}$ are applied only to the VLA action pathway.
The transition and Reward Model components provide imagined states and rewards
but the policy objective does not backpropagate through these components.
Their supervised updates are performed separately using logged driving data.

\section{More Experiments}
\label{sec:appendix_more_exp}

\begin{figure*}[t]
    \centering
    \begin{minipage}[t]{0.48\linewidth}
        \centering
        \includegraphics[width=0.93\linewidth]{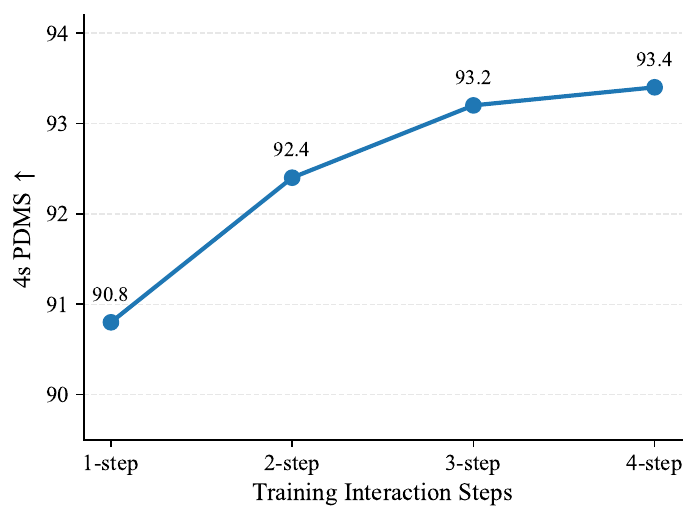}
        \caption{\textbf{Training interaction horizon.}}
        \label{fig:interaction_horizon}
    \end{minipage}\hfill
    \begin{minipage}[t]{0.48\linewidth}
        \centering
        \includegraphics[width=0.93\linewidth]{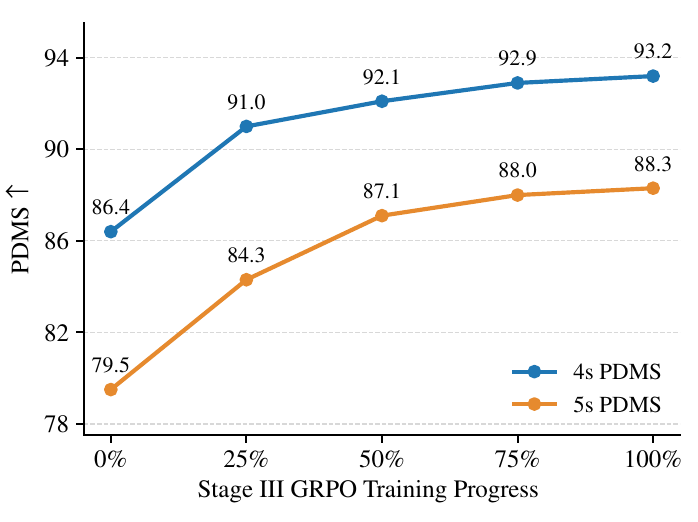}
        \caption{\textbf{Stage III improvement curve.}}
        \label{fig:grpo_policy_improvement}
    \end{minipage}
\end{figure*}

\subsection{Effect of Interaction Horizon}
\label{app:interaction_horizon}
As shown in Fig.~\ref{fig:interaction_horizon}, increasing the number of imagined interaction steps during training consistently improves the final 4s planning performance.
PDMS rises from 90.8 with one-step interaction to 93.2 with three steps, while extending to four steps yields only a marginal gain to 93.4.
Meanwhile, the \textcolor{black}{Stage III} training time increases substantially from about 3 days for three-step interaction to about 10 days for four steps.
This indicates that longer imagined interaction provides useful downstream experience, but the performance gain largely saturates beyond three steps while the training cost grows considerably.
We therefore use three interaction steps as the default setting.

\subsection{Progressive Policy Improvement}
\label{app:progressive_policy_improvement}
As shown in Fig.~\ref{fig:grpo_policy_improvement}, we evaluate the planning performance of intermediate policy checkpoints throughout Stage III optimization.
As training progresses, the 4s PDMS consistently increases from 86.4 to 93.2, while the 5s PDMS improves from 79.5 to 88.3, achieving gains of 6.8 and 8.8 points, respectively.
The larger improvement under continued planning indicates that imagined-interaction optimization particularly benefits subsequent decisions conditioned on policy-induced states.
These results demonstrate that the policy progressively improves through iterative learning from imagined experiences.

\begingroup
\color{black}
\subsection{Module Updates}
\label{app:module_updates}

We further investigate the effect of updating the training-time components during Stage III (Table~\ref{tab:module_updates}). Freezing the transition pathway reduces the 4s/5s PDMS from 93.2/88.3 to 91.9/85.5, while freezing the Reward Model yields 92.2/87.8. Freezing both further decreases performance to 90.4/83.1.

We also evaluate the two components on held-out NAVSIM scenes before and after Stage~III. The transition pathway gains 1.72~dB in PSNR at the fourth recursive step (Table~\ref{tab:rollout_tradeoff}), and the Reward Model's pairwise ranking accuracy rises from 78.46\% to 80.83\% (Sec.~\ref{app:reward_reliability}). Thus, the policy gains in Fig.~\ref{fig:grpo_policy_improvement} coincide with more accurate multi-step predictions and more reliable trajectory rankings.

\begin{table}[t]
\color{black}
\arrayrulecolor{black}
\captionsetup{font={color=black}}
\centering
\caption{\textbf{Ablation on module updates.}}
\label{tab:module_updates}
\setlength{\tabcolsep}{2pt}
\footnotesize
\begin{tabular}{lcc}
\toprule
\textbf{Variant} & \textbf{4s PDMS $\uparrow$} & \textbf{5s PDMS $\uparrow$} \\
\midrule
Freeze Transition & 91.9 & 85.5 \\
Freeze Reward Model & 92.2 & 87.8 \\
Freeze Both & 90.4 & 83.1 \\
\textbf{Full Model} & \textbf{93.2} & \textbf{88.3} \\
\bottomrule
\end{tabular}
\end{table}

\endgroup

\begingroup
\color{black}
\subsection{Quality of Imagined States}
\label{app:imagined_state_quality}

We evaluate imagined-state quality in terms of prediction fidelity and planning effectiveness. Under logged-action conditions, predicted transitions achieve a PSNR of 23.14 dB against ground-truth images. We further conduct an action-matched evaluation by fixing the first executed action to the logged action and comparing different second-step states. This action-matched setting differs from the policy-induced continuation evaluation in Table~\ref{tab:planning_interaction} and is used specifically to isolate the effect of state prediction quality. As shown in Table~\ref{tab:imagined_state_quality}, predicted transitions achieve 88.6 PDMS, only 0.5 points below GT transitions and 1.1 points below the oracle, while randomized transitions substantially degrade performance. These results indicate that imagined states preserve task-relevant information for continued planning.

\begin{table}[t]
\color{black}
\arrayrulecolor{black}
\captionsetup{font={color=black}}
\centering
\caption{\textbf{Ablation on imagined state quality.}}
\label{tab:imagined_state_quality}
\setlength{\tabcolsep}{3pt}
\footnotesize
\begin{tabular}{lc}
\toprule
\textbf{Second-step State} & \textbf{5s PDMS $\uparrow$} \\
\midrule
GT Visual Tokens (Oracle) & \textbf{89.7} \\
GT Transition Tokens + Decoder & 89.1 \\
Predicted Transitions (Ours) & 88.6 \\
Randomized Transition Outputs & 41.4 \\
\bottomrule
\end{tabular}
\end{table}

\endgroup

\begingroup
\color{black}
\subsection{Driving Skill Analysis}
\label{app:driving_skills}

As shown in Table~\ref{tab:driving_skills}, imagined-interaction optimization improves all five skills, increasing the unweighted mean success rate from 67.73\% to 74.45\%. The largest gains occur in overtaking (+15.55 points) and give-way (+10.00 points), which require interactions with surrounding traffic. InteractVLA achieves the highest mean among the single-front-view methods in this comparison and remains competitive with the six-camera BevAD baseline.

\begin{table*}[t]
\color{black}
\arrayrulecolor{black}
\captionsetup{font={color=black}}
\centering
\caption{\textbf{Comparison across Bench2Drive driving skills.} We report the success rates (\%) of five driving skills and their unweighted mean. Best and second-best results are highlighted in \textbf{bold} and \underline{underline}, respectively. Baseline results follow \cite{ling2026blue}, except LinkVLA \cite{wang2026unifying}.}
\label{tab:driving_skills}
\setlength{\tabcolsep}{4.5pt}
\renewcommand{\arraystretch}{1.05}
\resizebox{0.98\textwidth}{!}{%
\begin{tabular}{lccrrrrrr}
\toprule
\textbf{Method} & \textbf{Cam} & \textbf{LiDAR} & \textbf{Merge $\uparrow$} & \textbf{Overtake $\uparrow$} & \textbf{EmBrake $\uparrow$} & \textbf{GiveWay $\uparrow$} & \textbf{TSign $\uparrow$} & \textbf{Mean $\uparrow$} \\
\midrule
UniAD-Base \cite{hu2023_uniad} & 6$\times$ & $\checkmark$ & 14.10 & 17.78 & 21.67 & 10.00 & 14.21 & 15.55 \\
TF++ \cite{b2d_zimmerlin2024tfpp} & 1$\times$ & $\checkmark$ & 58.75 & 57.77 & 83.33 & 40.00 & 82.11 & 64.39 \\
DriveTrans \cite{b2d_jia2025drivetrans} & 6$\times$ & $\times$ & 17.57 & 35.00 & 48.36 & 40.00 & 52.10 & 38.60 \\
Hydra-NeXt \cite{b2d_li2025hydranext} & 2$\times$ & $\times$ & 40.00 & 64.44 & 61.67 & 50.00 & 50.00 & 53.22 \\
DiffusionDrive \cite{diffdrive} & 3$\times$ & $\checkmark$ & 50.63 & 26.67 & 68.33 & 50.00 & 76.32 & 54.38 \\
ORION \cite{fu2025orion} & 6$\times$ & $\times$ & 25.00 & 71.11 & 78.33 & 30.00 & 69.15 & 54.72 \\
HiP-AD \cite{b2d_tang2025hipad} & 6$\times$ & $\times$ & 50.00 & \textbf{84.44} & 83.33 & 40.00 & 72.10 & 65.98 \\
SimLingo \cite{simlingo} & 1$\times$ & $\times$ & 53.78 & 67.41 & 81.67 & 50.00 & 77.20 & 66.01 \\
ReCogDrive \cite{li2025recogdrive} & 6$\times$ & $\times$ & 29.73 & 20.00 & 69.09 & 20.00 & 71.34 & 42.03 \\
GeRo \cite{b2d_yasarla2026gero} & 6$\times$ & $\times$ & 40.06 & 78.24 & 87.32 & 50.00 & 76.83 & 66.49 \\
R2SE \cite{b2d_liu2026r2se} & 1$\times$ & $\checkmark$ & 53.33 & 61.25 & 90.00 & 50.00 & 84.21 & 67.76 \\
DeLL \cite{b2d_du2026dell} & 1$\times$ & $\times$ & 61.25 & 62.22 & 80.00 & \underline{60.00} & 81.05 & 68.90 \\
TakeVLA \cite{b2d_gao2026takevla} & 1$\times$ & $\times$ & \underline{63.64} & 64.44 & 91.67 & 50.00 & \textbf{85.48} & 71.05 \\
CriticVLA \cite{b2d_yang2026criticvla} & 1$\times$ & $\times$ & 61.28 & 76.30 & 88.33 & 50.00 & 81.06 & 71.39 \\
BevAD \cite{b2d_holtz2026bevad} & 6$\times$ & $\times$ & \textbf{71.67} & 74.07 & 75.56 & \textbf{76.67} & 75.44 & \textbf{74.68} \\
BLUE \cite{ling2026blue} & 1$\times$ & $\times$ & 61.44 & 80.00 & \underline{93.27} & 50.00 & \underline{84.74} & 73.89 \\
LinkVLA \cite{wang2026unifying} & 1$\times$ & $\times$ & 60.00 & 80.00 & \textbf{93.33} & 50.00 & 83.68 & 73.40 \\
\midrule
InteractVLA (Stage I) & 1$\times$ & $\times$ & 58.75 & 66.67 & 91.67 & 40.00 & 81.58 & 67.73 \\
\textbf{InteractVLA (Full)} & 1$\times$ & $\times$ & 62.50 & \underline{82.22} & \textbf{93.33} & 50.00 & 84.21 & \underline{74.45} \\
\bottomrule
\end{tabular}
}
\end{table*}

\endgroup

\begingroup
\color{black}
\subsection{Comparison with Simulator-Based Training}
\label{app:simulator_comparison}

Table~\ref{tab:simulator_comparison} compares Stage~III training cost and closed-loop driving performance on Bench2Drive. InteractVLA exceeds the reported DS and SR of CLEAR~\cite{shi2026clear} by 4.33 points and 6.77 percentage points, respectively. CLEAR uses a different architecture and GPU configuration, so we also train a CARLA baseline from the same initial InteractVLA policy.

In this controlled comparison, both runs use the same architecture, GRPO settings, and 32 NVIDIA A100 40GB GPUs. The CARLA baseline executes policy actions in the simulator and uses simulator-derived rewards. InteractVLA generates interactions through a world model trained on recorded driving observations and learns from interaction-aware feedback. Under the same Bench2Drive evaluation protocol, the two policies differ by only 0.02 points in DS and 0.05 percentage points in SR. Imagined interactions reduce Stage~III training time from 11 to 3 days ($3.67\times$ speedup) and GPU-hours from 8,448 to 2,304, a 72.7\% reduction in both measures.

\begin{table*}[t]
\color{black}
\arrayrulecolor{black}
\captionsetup{font={color=black}}
\centering
\caption{\textbf{Comparison of closed-loop training approaches.} We report RL training cost and Bench2Drive performance. The two InteractVLA runs share the same initial policy, GRPO settings, and hardware.}
\label{tab:simulator_comparison}
\setlength{\tabcolsep}{4pt}
\small
\begin{tabular}{lcccccc}
\toprule
\textbf{Method}
& \textbf{Training}
& \textbf{GPUs}
& \textbf{Time $\downarrow$}
& \textbf{GPU-hours $\downarrow$}
& \textbf{DS $\uparrow$}
& \textbf{SR (\%) $\uparrow$} \\
\midrule
CLEAR
& Simulator-based RL
& 32 V100 + 8 H100
& $\sim$6 days
& 5,760
& 86.80
& 69.50 \\
\midrule
InteractVLA
& Simulator-based RL (CARLA)
& 32 A100
& 11 days
& 8,448
& $\mathbf{91.15 \pm 0.13}$
& $\mathbf{76.32 \pm 0.62}$ \\
InteractVLA
& Imagined-interaction RL
& 32 A100
& \textbf{3 days}
& \textbf{2,304}
& $91.13 \pm 0.14$
& $76.27 \pm 0.67$ \\
\bottomrule
\end{tabular}
\end{table*}

\endgroup

\subsection{Inference Efficiency.}
We compare the inference efficiency of InteractVLA with DynVLA under the same setting, using a single NVIDIA A100 GPU with batch size 1 and BF16 precision.
InteractVLA achieves an inference latency of 0.39~s per planning step, compared with 0.47~s for DynVLA.
This improvement is primarily attributed to the absence of autoregressive textual or visual chain-of-thought generation at inference time.
Instead, our world-modeling pathway serves as a training-time interaction engine for generating imagined experience and is removed at deployment.
Consequently, InteractVLA directly predicts driving trajectories at inference, without additional reasoning rollouts.

\subsection{Ablation on Compact Transition Tokens}\label{sec:appendix_latency}
\begin{table*}[t]
\centering
\caption{\textbf{Ablation on compact transition modeling.}
We compare different transition representations during imagined interaction.}
\vspace{-2pt}
\label{tab:transition_ablation}
\setlength{\tabcolsep}{6pt}
\begin{tabular}{lcc}
\toprule
\textbf{Variant}
& \textbf{Interaction Time (s/sample) $\downarrow$}
& \textbf{4s PDMS $\uparrow$} \\
\midrule
w/o Transition              & 0.39 (only action)            & 91.3 \\
Full Prediction             & 1.20          & 92.5 \\
\rowcolor{blue!10}\textbf{Compact Transition Tokens}   & \textbf{0.55} & 93.2 \\
\bottomrule
\end{tabular}
\end{table*}
Table~\ref{tab:transition_ablation} studies different transition modeling strategies during imagined interaction.
Removing transition modeling yields the lowest interaction cost of 0.39~s/sample, but decreases the 4s PDMS to 91.3, indicating that explicitly modeling state transitions provides useful supervision for action learning.
Full future prediction improves the PDMS to 92.5, but substantially increases the interaction cost to 1.20~s/sample.
In contrast, our compact transition tokens achieve the best PDMS of 93.2 with only 0.55~s/sample, reducing the interaction cost by 54.2\% compared with full prediction.

We attribute this improvement to two possible factors.
First, predicting compact transition tokens avoids reconstructing redundant visual details, allowing the model to focus its capacity on action-relevant information and action prediction.
Second, transition tokens explicitly capture scene dynamics, such as the motion and state changes of surrounding agents, which are more directly coupled with the consequences of ego actions than full observation reconstruction.
Together, these results suggest that compact transition modeling provides a more effective and efficient interface between world dynamics and action learning.

\begingroup
\color{black}
\subsection{Reward Model Reliability}
\label{app:reward_reliability}

NAVSIM v1 evaluates ego trajectories against surrounding traffic that follows its logged motion. We therefore supervise the Reward Model's NC and TTC estimates with replay-derived scores. To evaluate these estimates on navtest, we combine them with replay-based DAC, EP, and Comfort to compute PDMS. In Table~\ref{tab:reward_reliability}, the demonstration-only model assigns high scores even to yaw deviations and unnecessary stops. Training with trajectory perturbations brings the predicted scores closer to the replay reference in all four categories. On the normalized 0--1 PDMS scale, the mean absolute error across the four category scores decreases from 0.00625 before Stage~III to 0.00250 afterward.

We next rank 32 candidate trajectories per navtest scene by replay-derived PDMS. Before Stage~III, the predicted ranking has a Spearman correlation of 0.570 with this reference and correctly orders 78.46\% of trajectory pairs. WAC~\citep{zhang2026worldactioncritic} reports 0.551 and 77.11\%, respectively, on independently generated candidates. After Stage~III, pairwise accuracy increases to 80.83\%.

During imagined rollouts, the Reward Model estimates NC and TTC from predicted transitions. As imagined states diverge from logged observations, the interaction-aware feedback gives less weight to replay and more to these learned estimates (Sec.~\ref{app:interaction_feedback}). GRPO uses this feedback to compute relative advantages within each group of $K=8$ interactions sampled from the same initial observation (Sec.~\ref{app:grpo}). To test whether the model distinguishes trajectories within a group, we compare its ranking of these eight policy samples with the ranking from independently computed reference rewards. The within-group Spearman correlation is 0.832.

\begin{table}[t]
\color{black}
\arrayrulecolor{black}
\captionsetup{font={color=black}}
\centering
\caption{\textbf{Reward Model evaluation on perturbed trajectories.} Replay-derived PDMS and predicted scores on NAVSIM v1 navtest use a 0--100 scale. The last column shows our model before Stage~III.}
\label{tab:reward_reliability}
\setlength{\tabcolsep}{3pt}
\begin{tabular}{lccc}
\toprule
\textbf{Perturbation}
& \textbf{GT PDMS}
& \textbf{Demo-only RM}
& \textbf{Ours} \\
\midrule
Speed Reduction  & 91.9 & 93.2 & \textbf{92.1} \\
Speed Increase   & 86.2 & 94.1 & \textbf{85.6} \\
Yaw Deviation    & 71.6 & 93.4 & \textbf{72.3} \\
Unnecessary Stop & 62.7 & 93.1 & \textbf{63.7} \\
\bottomrule
\end{tabular}
\end{table}

\endgroup

\begingroup
\color{black}
\subsection{Ablation on Architecture and Training Strategy}
\label{app:architecture_training}
\label{app:fairness_comparison}

We investigate the contributions of model architecture and training strategy by evaluating two architectures under different training pipelines. For the autoregressive DynVLA architecture, we adapt the prediction order to generate action-conditioned transition tokens while preserving its original autoregressive formulation. Both architectures use the same transition-token representation and independently generate imagined states.

\begin{table}[t]
\color{black}
\arrayrulecolor{black}
\captionsetup{font={color=black}}
\centering
\caption{\textbf{Ablation on architecture and training strategy.} We compare different architectures and training pipelines under standard and continued planning.}
\label{tab:architecture_training}
\setlength{\tabcolsep}{3pt}
\footnotesize
\begin{tabular}{lccc}
\toprule
\textbf{Architecture}
& \textbf{Training}
& \makecell{\textbf{4s PDMS}\\$\uparrow$}
& \makecell{\textbf{5s PDMS}\\$\uparrow$} \\
\midrule
DynVLA & DynVLA & 91.7 & 79.9 \\
\makecell[l]{Asymmetric Dual\\Transformer} & DynVLA & 91.5 & 80.3 \\
DynVLA & InteractVLA & 91.9 & 82.8 \\
\makecell[l]{\textbf{Asymmetric Dual}\\\textbf{Transformer}} & \textbf{InteractVLA} & \textbf{93.2} & \textbf{88.3} \\
\bottomrule
\end{tabular}
\end{table}

As shown in Table~\ref{tab:architecture_training}, the two architectures achieve comparable performance under DynVLA training. Imagined-interaction optimization improves both architectures, with 5s PDMS gains of 2.9 and 8.0 points for DynVLA and our Asymmetric Dual Transformer, respectively. The larger improvement of our architecture suggests that its asymmetric design more effectively leverages imagined interactions for policy optimization, particularly under continued planning.
\endgroup

\begingroup
\color{black}
\subsection{Error Accumulation and Interaction-Horizon Trade-off}
\label{sec:rollout_tradeoff}

\noindent \textbf{Prediction Error Accumulation.}
We compare GT-conditioned prediction (GT) and self-conditioned rollout (SC) on held-out NAVSIM scenes under identical logged actions. GT uses the logged visual context at each step, while SC conditions on its own preceding prediction. In Table~\ref{tab:rollout_tradeoff}, GT maintains a PSNR of approximately 23~dB across four steps. Before Stage~III, SC drops from 23.14 to 18.39~dB over the same horizon. Stage~III improves SC fidelity at every depth. The largest gain occurs at step four, where PSNR rises to 20.11~dB, indicating less error accumulation during recursive prediction.

\begin{figure}[!t]
\captionsetup{type=table,font={color=black}}
\color{black}
\arrayrulecolor{black}
\centering
\setlength{\tabcolsep}{4pt}
\small
\caption{\textbf{Prediction error accumulation.} PSNR (dB, $\uparrow$) at each rollout depth. We evaluate self-conditioned predictions before and after Stage~III.}
\label{tab:rollout_tradeoff}
\begin{tabular}{cccc}
\toprule
& & \multicolumn{2}{c}{Self-conditioned} \\
\cmidrule(lr){3-4}
Depth & GT & Before Stage~III & After Stage~III \\
\midrule
1 & 23.14 & 23.14 & 23.39 \\
2 & 23.03 & 22.57 & 22.75 \\
3 & 22.76 & 21.02 & 21.79 \\
4 & 23.40 & 18.39 & 20.11 \\
\bottomrule
\end{tabular}

\vspace{5mm}
\caption{\textbf{Interaction horizon and trajectory diversity.} Trajectory diversity and planning performance across training interaction horizons.}
\label{tab:interaction_horizon}
\begin{tabular}{ccc}
\toprule
Steps & Diversity (m) $\uparrow$ & PDMS $\uparrow$ \\
\midrule
1 & 0.36 & 90.8 \\
2 & 1.26 & 92.4 \\
3 & 2.31 & 93.2 \\
4 & 4.58 & 93.4 \\
\bottomrule
\end{tabular}
\end{figure}

\noindent \textbf{Interaction Horizon and Trajectory Diversity.}
We further measure training-data diversity using the group-wise average pairwise L2 distance between sampled trajectories over a fixed time window, avoiding differences caused solely by trajectory duration. As shown in Table~\ref{tab:interaction_horizon}, trajectory diversity increases from 0.36 to 4.58 m as the training interaction horizon extends from one to four steps. However, planning improvements gradually saturate, with only a 0.2-point PDMS gain from three to four steps, despite training time increasing from approximately 3 to 10 days. Together with the accumulated prediction errors, these results motivate our default three-step interaction horizon as a trade-off between diverse imagined experiences, prediction fidelity, and computational efficiency.
\par
\endgroup

\section{More Visualizations}
\label{app:vis}

\ifdefined\CVPRCompact
\begin{figure*}[t]
    \centering
    \includegraphics[width=\linewidth]{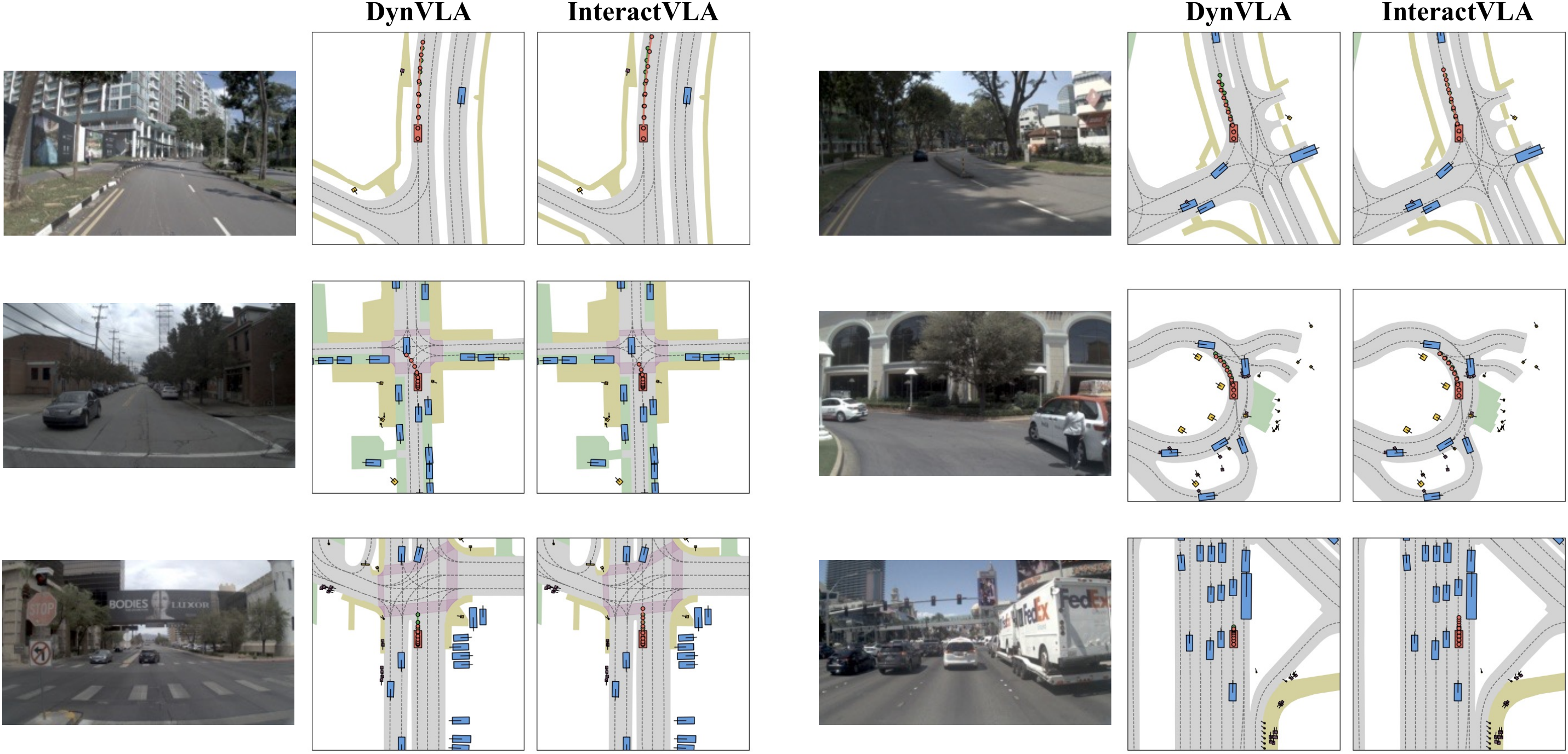}
    \caption{
        \textbf{Qualitative comparison between DynVLA and InteractVLA.} Representative driving scenes and the corresponding predicted ego trajectories are visualized in BEV. InteractVLA exhibits more consistent trajectory prediction across diverse interactive driving scenarios.
    }
    \label{fig:vis}
\end{figure*}

\fi

\begin{figure}[!t]
    \centering
    \includegraphics[width=\linewidth]{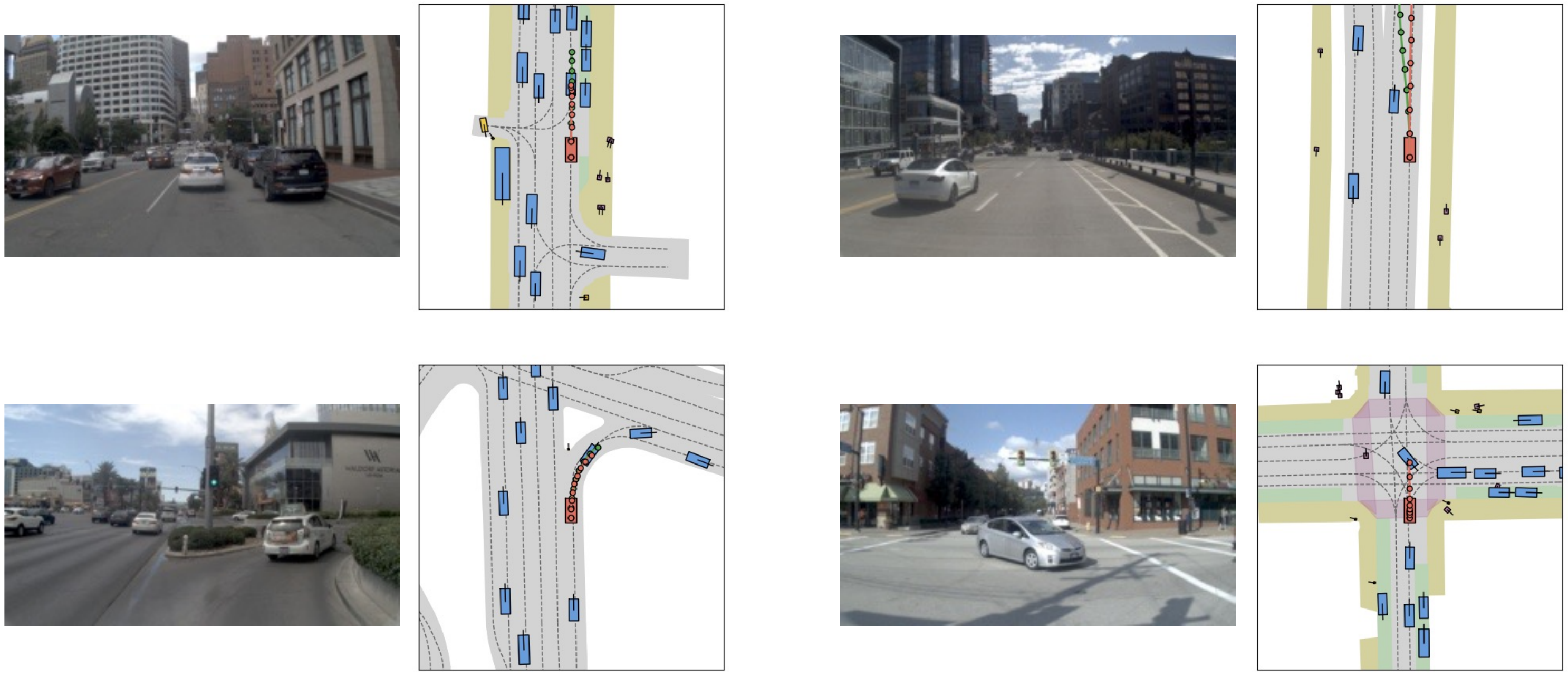}
    \caption{\textbf{Failure cases of InteractVLA.}
    The policy may behave conservatively in dense traffic and turning scenarios, deviate from the ground truth to avoid potential conflicts, or overlook latent risks from surrounding vehicles, highlighting the challenge of interaction-aware planning.}
    \label{fig:failure_cases}
\end{figure}
\subsection{Failure Cases}
As shown in Figure~\ref{fig:failure_cases}, the remaining failures mainly stem from imperfect interaction forecasting in complex urban scenarios. In the two cases on the left, the ego vehicle is overly conservative in dense traffic and during a right turn, leading to slightly slower progress than the expert trajectory. In the upper-right case, the model performs a lane change to the left, deviating from the ground truth, likely because it anticipates the leading vehicle may start abruptly. In the lower-right case, the model initiates motion after observing a green light and the turning vehicle ahead nearly clearing the intersection, but overlooks the potential risk of a following vehicle behind it. These examples indicate that, while the model generally captures the high-level driving intent, it can still struggle to accurately anticipate subtle multi-agent interactions, especially when balancing safety and efficiency.

\begin{figure*}[!t]
    \centering
    \includegraphics[width=0.94\linewidth]{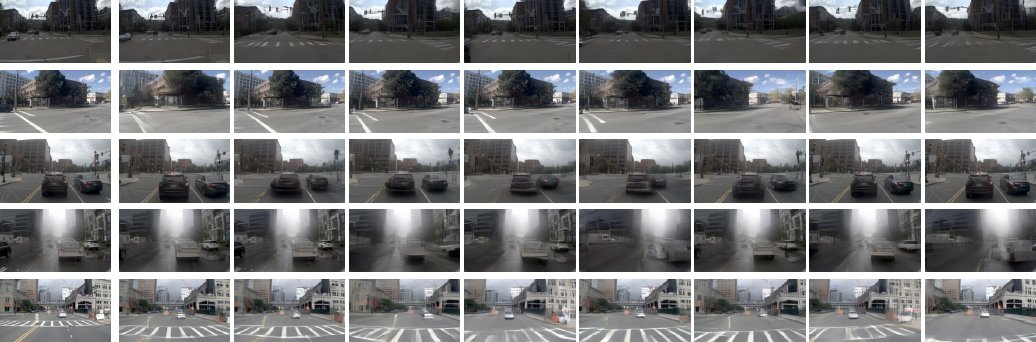}
    \caption{\textbf{Visualization of imagined interaction rollouts.}
    Each row shows a logged observation (left) followed by eight imagined rollouts from the same scene. The rollouts are similar in simple scenes and more diverse at intersections and in dense traffic.}
    \label{fig:rollout}
\end{figure*}
\subsection{Imagined Interaction}
Fig.~\ref{fig:rollout} visualizes $K=8$ imagined rollouts generated
from the same logged context during training.
For relatively simple scenes, the predicted futures remain visually
consistent across rollouts.
In contrast, intersections and dense-traffic scenarios exhibit more
pronounced variations, where future observations are more strongly
affected by interactions among the ego vehicle and surrounding traffic.
This diversity provides richer imagined experience for learning under
interactive driving scenarios.

\section{Additional Related Work}
\label{sec:additional_related_work}

To complement the related work discussed in the main paper, we provide
additional background on conventional end-to-end driving approaches and
recent Vision-Language-Action (VLA) models considered in our closed-loop
comparison on Bench2Drive.

\noindent\textbf{Conventional End-to-End Autonomous Driving.}
Before the emergence of VLA-based driving models, end-to-end autonomous
driving primarily focused on directly mapping sensory observations to
trajectories or low-level control commands.
TCP~\citep{wu2022tcp} jointly predicts trajectories and vehicle
controls, using trajectory prediction to facilitate multi-step control.
UniAD~\citep{hu2023_uniad} formulates autonomous driving as a
planning-oriented framework that jointly models perception, prediction,
and planning through shared query representations.
VAD~\citep{jiang2023vad} further introduces a fully vectorized scene
representation, representing surrounding agents and map elements as
structured constraints for trajectory planning.
DriveAdapter~\citep{jia2023driveadapter} bridges perception and planning
through feature-level adaptation between a perception student and a
privileged planning teacher.
In a different direction, AD-MLP~\citep{zhai2023rethinking} demonstrates
that strong open-loop planning performance can be obtained using only
ego-state information, highlighting the limitations of evaluating planning
solely under logged open-loop settings.
Together, these methods establish strong foundations for end-to-end
trajectory planning, but do not explicitly leverage the semantic reasoning
and world knowledge provided by large vision-language models.

\noindent\textbf{Vision-Language-Action Models for Autonomous Driving.}
Recent works incorporate pretrained vision-language models into
end-to-end driving to enhance semantic understanding, reasoning, and
action generation.
ORION~\citep{fu2025orion} combines long-term temporal aggregation,
language-based driving reasoning, and generative trajectory prediction,
with the goal of better aligning semantic reasoning with continuous
driving actions.
AutoVLA~\citep{zhou2026autovla} unifies reasoning and trajectory
generation within an autoregressive VLA and further introduces
reinforcement fine-tuning based on GRPO to adaptively balance fast
trajectory prediction and explicit reasoning.
SimLingo~\citep{simlingo} jointly addresses closed-loop driving,
vision-language understanding, and language-action alignment through a
camera-only VLA formulation.
PixelPilot~\citep{tang2026pixelpilot} instead performs planning in the
image plane and deterministically lifts predicted trajectories into 3D,
providing a sensor-agnostic interface for scalable VLA training.

More recent approaches explore specialized architectures and action
representations to improve closed-loop performance and inference
efficiency.
AutoMoT~\citep{huang2026automot} adopts an asynchronous
Mixture-of-Transformers architecture, sharing attention between reasoning
and action pathways while executing different tasks at different
frequencies.
AnchorVLA~\citep{liu2026anchorvla} introduces trajectory-pattern anchors
as an explicit interface between high-level driving decisions and
continuous trajectory refinement, avoiding lengthy autoregressive
coordinate generation.
BLUE~\citep{ling2026blue} observes that language reasoning is not equally
beneficial for all driving situations and introduces a lightweight gate
that selectively activates language generation when needed.
LinkVLA~\citep{wang2026unifying} unifies language and action tokens within
a shared discrete codebook, strengthening language-action alignment while
reducing the overhead of autoregressive trajectory generation.

\noindent\textbf{Relation to InteractVLA.}
InteractVLA complements advances in VLA reasoning, language-action alignment,
action representation, and inference efficiency by training the driving policy
on the downstream consequences of its own decisions in imagined traffic.

\end{document}